\documentclass[10pt,twocolumn,letterpaper]{article}
\usepackage[pagenumbers]{cvpr}
\providecommand{\nolinenumbers}{}
\usepackage[T1]{fontenc}
\usepackage{bm,pifont,needspace,placeins,stfloats}
\usepackage{array,colortbl}
\definecolor{cvprblue}{rgb}{0.21,0.49,0.74}
\usepackage[pagebackref,breaklinks,colorlinks,allcolors=cvprblue]{hyperref}
\definecolor{referencegray}{gray}{0.45}
\definecolor{rankblue1}{HTML}{7FB9DA}
\definecolor{rankblue2}{HTML}{BDD7EC}
\definecolor{rankblue3}{HTML}{DFECF7}

\definecolor{scoregain}{rgb}{0.0,0.40,0.24}
\definecolor{scoreloss}{rgb}{0.70,0.16,0.13}
\newcommand{\trainyes}{\ding{52}}
\newcommand{\trainno}{\ding{56}}

\def\confName{CVPR}
\def\confYear{2027}
\title{PGSeg: Color-Prompted Generative Segmentation\\
with Palette-Guided Refinement}
\newcommand{\pgsegauthorblock}{%
  \begin{minipage}{\dimexpr\textwidth-2\tabcolsep\relax}
    \centering
    {\normalsize
      Xiangtian Guo$^{1}$ \quad
      Zhenyuan Chen$^{1}$\thanks{Corresponding authors: Zhenyuan Chen and Xiang Li.} \quad
      Xiang Li$^{2,1,3}$\footnotemark[1] \quad Ming-Ming Cheng$^{2,1}$\par}
    \vspace{3pt}
    {\fontsize{9}{10.5}\selectfont
      $^{1}$VCIP, College of Computer Science, Nankai University, China;
      $^{2}$NKIARI, Shenzhen Futian, Nankai University, China;\\
      $^{3}$AAIS, Nankai University, China.\par}
    \vspace{3pt}
    {\fontsize{8.5}{10}\selectfont\ttfamily
      guoxiangtian@mail.nankai.edu.cn; zhenyuanchen@mail.nankai.edu.cn; xiang.li.implus@nankai.edu.cn\par}
  \end{minipage}%
}
\author{\pgsegauthorblock}
\makeatletter
\patchcmd{\@maketitle}{\vspace*{24pt}}{\vspace*{5pt}}{}%
  {\PackageError{pgseg}{Unable to adjust title spacing}{}}
\patchcmd{\@maketitle}{\vspace*{12pt}}{\vspace*{-3.421pt}}{}%
  {\PackageError{pgseg}{Unable to adjust author spacing}{}}
\makeatother
\hypersetup{pdfauthor={Xiangtian Guo, Zhenyuan Chen, Xiang Li, Ming-Ming Cheng}}
\usepackage{float}
\floatstyle{ruled}
\newfloat{pgsegalgorithm}{tbp}{loa}[section]
\newcommand{\pgsegAlgorithmName}{Algorithm}
\floatname{pgsegalgorithm}{\pgsegAlgorithmName}
\floatstyle{plain}
\renewcommand{\thepgsegalgorithm}{\thesection\arabic{pgsegalgorithm}}

\definecolor{pgseggray}{gray}{0.42}
\definecolor{pgsegnum}{gray}{0.55}
\definecolor{pgsegmeta}{gray}{0.28}
\newcounter{pgsegline}
\newsavebox{\pgseglinebox}
\newlength{\pgseglineavailable}
\newenvironment{pgsegcode}{%
  \begingroup\fontsize{9}{11.4}\selectfont\raggedright
  \setlength{\parindent}{0pt}\setlength{\parskip}{0pt}
  \setcounter{pgsegline}{0}%
}{\par\endgroup}
\newcommand{\pgsegLine}[2][0]{%
  \stepcounter{pgsegline}%
  \sbox{\pgseglinebox}{\strut #2\strut}%
  \setlength{\pgseglineavailable}{\dimexpr\linewidth-15pt-#1pt\relax}%
  \typeout{PGSEG-LINE \thepgsegalgorithm/\thepgsegline: \the\wd\pgseglinebox; available: \the\pgseglineavailable}%
  \ifdim\wd\pgseglinebox>\pgseglineavailable
    \PackageError{pgseg-pseudocode}{Algorithm \thepgsegalgorithm\space line \thepgsegline\space exceeds the column}{Split the line rather than shrinking the font.}%
  \fi
  \noindent\makebox[15pt][r]{{\color{pgsegnum}\fontsize{7.6}{9}\selectfont\thepgsegline:}\hspace{4pt}}%
  \hspace*{#1pt}\usebox{\pgseglinebox}\par\vspace{1.6pt}}

\begin{document}
\maketitle
\enlargethispage{18pt}
\raggedbottom
\begin{abstract}
Image generation models are capable of producing segmentation masks directly from color prompts.
This paradigm allows a single frozen model to support arbitrary class vocabularies and encode multiple classes in one generation, as categories are specified by prompts rather than network weights.
Nonetheless, it is difficult to balance segmentation accuracy and computational cost: multi-step sampling incurs heavy overhead with limited accuracy gains, while reducing sampling steps leads to large regions with weak color responses.
We present Palette-Guided Generative Segmentation (PGSeg), trained with mixed long-tailed timestep sampling and a finite RGB palette.
The palette not only packs multiple classes into a single generation request but also makes predictions verifiable by matching decoded masks against target colors.
In our palette-guided few-step inference, corrective signals obtained from verification are fed back to the latent state before the second prediction to recover region coverage.
PGSeg achieves state-of-the-art accuracy among diffusion-based methods on COCO-Object (66.36 mIoU), COCO-Stuff (54.41 mIoU), and ADE20K (64.41 mIoU).
Across five open-vocabulary benchmarks, it reaches an average mIoU of 42.63, surpassing DiGSeg by 2.79 points on average and up to 6.23 points on PC-459, while running $1.26\times$, $8.16\times$, and $11.82\times$ faster than DiGSeg, SenseNova-Vision, and full sampling, respectively.
Code is available at {\urlstyle{same}\url{https://github.com/chenxi127/PGSeg}}.
\vspace{-\baselineskip}
\end{abstract}

\section{Introduction}
\label{sec:introduction}

\begin{figure}[!t]
  \centering
  \includegraphics[width=\columnwidth]{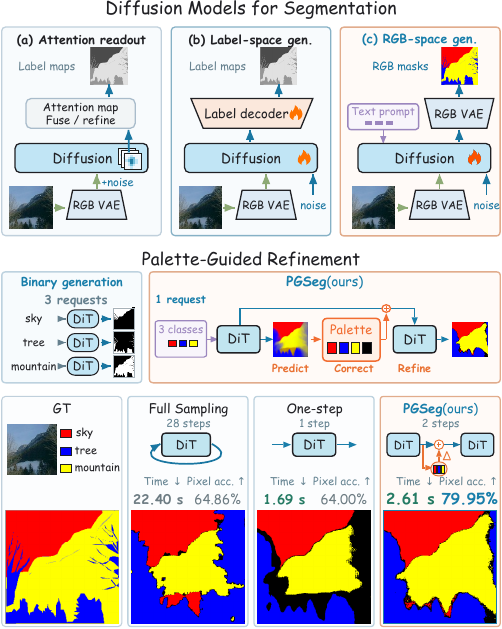}
  \caption{Top: Comparison of diffusion-based segmentation approaches.
  Middle: PGSeg uses color prompts to generate multiclass masks in a single request and applies palette-guided refinement.
  Bottom: a comparison of full sampling, one-step sampling, and PGSeg on the same example.
  Pixel acc. is the fraction of correctly classified valid pixels in this example.}
  \label{fig:intro-comparison}
  \vspace{-2pt} 
\end{figure}

Image segmentation partitions an image into semantically coherent regions and is fundamental to scene understanding~\citep{shelhamer2017fcn,zhao2017openvocabulary}.
This task has long been addressed by supervised discriminative models that learn mappings from images to predefined class labels.
Despite the shift from per-pixel classification~\citep{chen2018deeplab,zhao2017pspnet,xie2021segformer,guo2022segnext,fu2025segman} to mask classification~\citep{cheng2021maskformer,cheng2022maskedbenchmark,li2023maskdino,jain2023oneformer}, their predictions remain restricted to classes defined by the training annotations.
In contrast, pretrained generative models learn semantic and spatial priors from large-scale image--text data~\citep{rombach2022ldm,podell2024sdxl,sd3,saharia2022imagen,bfl2024flux1dev}, providing transferable visual knowledge beyond a single segmentation dataset and its fixed vocabulary~\citep{xu2023open,wang2025diffusion}.
These priors are implicit in the models' internal representations and generation processes~\citep{tang2023daam,kim2026seg4diff}.
The key question is therefore how to translate these priors into explicit mask predictions.

Existing generative segmentation methods follow three main paradigms (Fig.~\ref{fig:intro-comparison}, top).
Attention-readout approaches extract masks from coarse internal attention maps, relying on separate heuristic aggregation or refinement stages to recover complete regions and sharp boundaries~\citep{wang2025diffusion,sun2026iseg,kim2026seg4diff} (Fig.~\ref{fig:intro-comparison}(a)).
Label-space generation directly synthesizes dense masks but requires task-specific label encodings and decoders~\citep{ji2023ddp,chen2023pix2seqd,van2024simple} (Fig.~\ref{fig:intro-comparison}(b)), which often tie predictions to a fixed vocabulary~\citep{ji2023ddp,chen2023pix2seqd}.
RGB-space generation avoids architectural modification by representing masks in the generator's native RGB output space~\citep{wang2024semflow} (Fig.~\ref{fig:intro-comparison}(c)).
Within this paradigm, binary mask methods encode one target category at a time in black and white, requiring repeated forward passes per image~\citep{yang2026genmask,wang2026digseg,qu2026rlfseg}.
Recent work demonstrates that color-prompted generators can bind multiple categories to distinct colors and synthesize a joint multiclass RGB mask in a single request~\citep{geng2024instructdiffusion,gabeur2026image,han2026sensenovavision} (Fig.~\ref{fig:intro-comparison}, middle), preserving the model's native interface across arbitrary vocabularies.

Despite this flexibility, color-prompted segmentation faces a fundamental tension between sampling efficiency and pixel-level accuracy.
Diffusion trajectories typically establish coarse semantic layouts early before refining high-frequency appearance details~\citep{du2025postdiff}.
However, segmentation masks require consistent class colors within semantic regions rather than photorealistic textures.
The initial endpoint estimate from pure noise already captures the primary semantic layout (Fig.~\ref{fig:intro-comparison}, bottom), though weak color responses leave parts of objects unassigned.
Existing color-prompted methods run the full multi-step denoising process~\citep{han2026sensenovavision}.
This strengthens color responses and expands coverage, but it also amplifies early color errors, assigning wrong categories to previously unassigned pixels or overwriting initially correct ones, and incurs substantial latency.
Crucially, unlike open-ended image synthesis, color-prompted segmentation specifies its target colors in the prompt.
This raises a natural question: can we use these known target colors as an explicit corrective signal to refine the initial prediction in just a few steps?

We answer this affirmatively with \textbf{Palette-Guided Generative Segmentation} (PGSeg), which decomposes color-prompted segmentation into initial mask prediction and palette-guided refinement (Fig.~\ref{fig:intro-comparison}, middle right).
Specifically, PGSeg draws request colors from a fixed, finite RGB palette and adapts a pretrained diffusion transformer~\citep{bfl2024flux1dev} via lightweight mask-branch LoRA fine-tuning.
To enable accurate few-step inference, we train the model with mixed long-tailed timestep sampling, combining a point mass at the pure-noise endpoint with a high-noise-biased long-tailed distribution.
This schedule concentrates supervision on one-step prediction from pure noise while covering adjacent high-noise states used during refinement.
At inference time, we decode the initial endpoint estimate into RGB space, snap confident foreground pixels to their nearest requested palette colors while preserving continuous weak responses on unassigned pixels, and inject the resulting correction into an intermediate state as a latent residual.
A single feedback-guided re-prediction then completes the mask in two sampling steps, recovering region coverage without letting multi-step denoising compound misclassifications.

Across standard semantic and open-vocabulary benchmarks, PGSeg improves both segmentation accuracy and inference efficiency.
When trained with task-specific supervision, PGSeg sets a new state of the art among diffusion-based methods on COCO-Object (66.36 mIoU), COCO-Stuff (54.41 mIoU), and ADE20K (64.41 mIoU).
For open-vocabulary segmentation trained solely on COCO-Stuff, it achieves an average mIoU of 42.63 across five benchmarks, surpassing DiGSeg~\citep{wang2026digseg} by 2.79 points on average and by up to 6.23 points on PC-459, while running $1.26\times$ faster than DiGSeg, $8.16\times$ faster than SenseNova-Vision~\citep{han2026sensenovavision}, and using $12.16\times$ fewer FLOPs than full sampling.

Our main contributions are summarized as follows:
\begin{itemize}[leftmargin=*,itemsep=2pt,topsep=2pt]
  \item \textbf{Mixed long-tailed timestep sampling.}
  We adapt a pretrained image generator with LoRA and train it under a mixture of a pure-noise point mass and a high-noise-biased long-tailed distribution, concentrating supervision on the one-step prediction used at inference.
  \item \textbf{Palette-guided few-step inference.}
  We verify initial RGB mask predictions against the request palette and feed the correction back as a latent residual, improving region coverage in just two steps.
  \item \textbf{State-of-the-art accuracy and efficiency.}
  PGSeg achieves top accuracy among diffusion-based methods on three semantic segmentation benchmarks and the highest average mIoU across five open-vocabulary benchmarks, while maintaining low inference latency.
\end{itemize}

\begin{figure*}[!t]
  \centering
  \includegraphics[width=\textwidth]{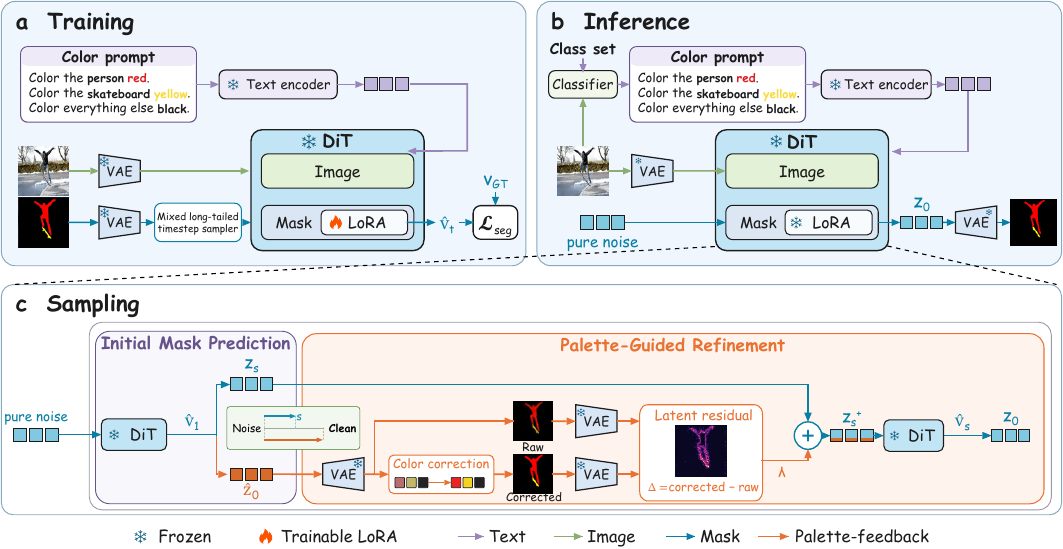}
  \caption{\textbf{PGSeg overview.}
  (a) Training with a shared RGB VAE and mixed long-tailed timestep sampling; only the mask-branch LoRA is trained.
  (b) Image-conditioned inference, with predicted classes converted into color prompts for multiclass RGB-mask generation.
  (c) Palette-guided few-step inference through initial mask prediction, palette feedback, and feedback-guided re-prediction.}
  \label{fig:overview}
\end{figure*}

\section{Related Work}
\label{sec:related-work}

\subsection{Diffusion Models for Segmentation}
Diffusion models link textual concepts to image regions through attention.
DiffSegmenter~\citep{wang2025diffusion} and iSeg~\citep{sun2026iseg} combine cross-attention and self-attention to recover segmentation regions, while Seg4Diff~\citep{kim2026seg4diff} exploits semantic alignment in selected layers of diffusion Transformers.
Related methods recover masks from selected or refined internal responses~\citep{lin2025invseg,sun2025cliper,mahatha2026nerve,helbling2025conceptattention,couairon2024diffcut,namekata2024emerdiff}, or train pixel classifiers and segmentation heads on diffusion features~\citep{baranchuk2022labelefficient,zhao2023vpd,kondapaneni2024tadp,xu2023open}.
Label-space generation instead denoises masks using task-specific label encodings or mask autoencoders~\citep{amit2021segdiff,ji2023ddp,chen2023pix2seqd,sun2025diffmatch,van2024simple,ulmer2025ocdit}.
PGSeg generates segmentation masks directly in the image generator's original latent space, without intermediate label readout or adaptation of a dedicated mask encoder or decoder.

Image generation models can also express segmentation annotations through their RGB outputs~\citep{geng2024instructdiffusion,wang2024semflow}.
DiGSeg~\citep{wang2026digseg}, GenMask~\citep{yang2026genmask}, RLFSeg~\citep{qu2026rlfseg}, and FlowDIS~\citep{sargsyan2026flowdis} generate binary masks, requiring repeated class-specific requests for multiclass prediction.
Vision Banana~\citep{gabeur2026image} and SenseNova-Vision~\citep{han2026sensenovavision} unify visual tasks, including color-prompted segmentation, through large-scale pretraining and instruction tuning.
Their mask generation still requires multiple denoising steps.
For parameter-efficient adaptation~\citep{rebuffi2017residual,houlsby2019parameter,chen2026trustadaptation}, PGSeg fine-tunes only mask-branch LoRA~\citep{hu2022lora} parameters for color-prompted segmentation.
Palette feedback guides two-step inference, improving color responses and region coverage while reducing sampling cost.

\subsection{Sampling for Generative Segmentation}
Inference cost in diffusion-based segmentation depends on the denoising steps required by each mask prediction approach.
Attention-readout methods need only a single forward pass at a selected timestep to extract internal segmentation responses from the input image~\citep{tian2024diffuse,wang2025diffusion,sun2026iseg,kim2026seg4diff,helbling2025conceptattention,couairon2024diffcut,sun2025cliper,mahatha2026nerve}.
Both label-space generation and RGB-mask generation instead synthesize masks directly, so their sampling strategies must reduce denoising cost while preserving segmentation accuracy.

To reduce sampling cost, DDP~\citep{ji2023ddp} uses asymmetric sampling intervals, while GenMask~\citep{yang2026genmask} generates a mask from pure noise in one prediction.
Flow-based methods also explore efficient image-to-mask transport~\citep{wang2024semflow,caetano2026symmflow,sargsyan2026flowdis}, with RLFSeg~\citep{qu2026rlfseg} using adaptive one-step sampling.
PGSeg uses palette information from color prompts for both output specification and refinement.
This refinement preserves color responses with few sampling steps, without additional training or separate post-processing.

\section{Method}
\label{sec:method}

\subsection{Color-Prompted Generative Segmentation}
\label{sec:problem-formulation}
\label{sec:architecture}
Given an image $x\in\mathbb R^{H\times W\times 3}$ and requested semantic classes $\mathcal C$, PGSeg predicts a pixel-level segmentation map $\hat Y$:
\begin{equation}
\hat Y=F_\psi(x,\mathcal C)
\in(\mathcal C\cup\{\varnothing\})^{H\times W}.
\label{eq:problem-formulation}
\end{equation}
Here, $H$ and $W$ denote image height and width, and $F_\psi$ is the sampling and label-decoding pipeline with trainable parameters $\psi$.
The symbol $\varnothing$ denotes pixels not assigned to a requested class.
PGSeg generates RGB masks conditioned on the image and recovers semantic labels through class--color mappings.

We represent multiple classes in an RGB mask using a finite RGB palette $\mathcal P$, a fixed set of available colors including black.
A color prompt $u$ assigns distinct foreground colors to the $K$ requested classes through the mapping $\mathcal A(u)=\{(y_k,\rho_k)\}_{k=1}^{K}$, where $y_k$ is a requested class, $\rho_k\in\mathcal P$ is its color, and $K\leq K_{\max}$, with $K_{\max}$ the maximum number of classes per request.
The target RGB mask $m$ encodes requested class regions with their assigned colors; black denotes the background of the current request.
Because the class--color mapping is specified by the request, the model supports open-vocabulary segmentation.
During training, we randomly group annotated classes and assign colors within each group to construct paired color prompts and RGB masks.
Varying the assignments trains the model to determine output colors from the current prompt.

We adapt the pretrained image generation model FLUX.1-dev~\citep{bfl2024flux1dev} with image-conditioning and mask-generation branches in a shared diffusion transformer (DiT)~\citep{peebles2023dit} (Fig.~\ref{fig:overview}(a)).
The image $x$ and target mask $m$ are encoded by the original pretrained RGB VAE encoder $E$ as $z_0^x=E(x)$ and $z_0=E(m)$.
Both latents are flattened into token sequences, and matching spatial locations share positional indices.
The image latent stays clean and fixed as the mask latent varies with the noise timestep.
Joint attention connects both branches with the caption $c$ and color prompt $u$, and the mask branch predicts velocity.
We optimize only the mask-branch LoRA~\citep{hu2022lora} parameters $\psi$, keeping the VAE, text encoders, and DiT backbone frozen.

\subsection{Mixed Long-Tailed Timestep Sampling}
\label{sec:segmentation-training}

\begin{figure*}[!t]
\centering
\includegraphics[width=\textwidth]{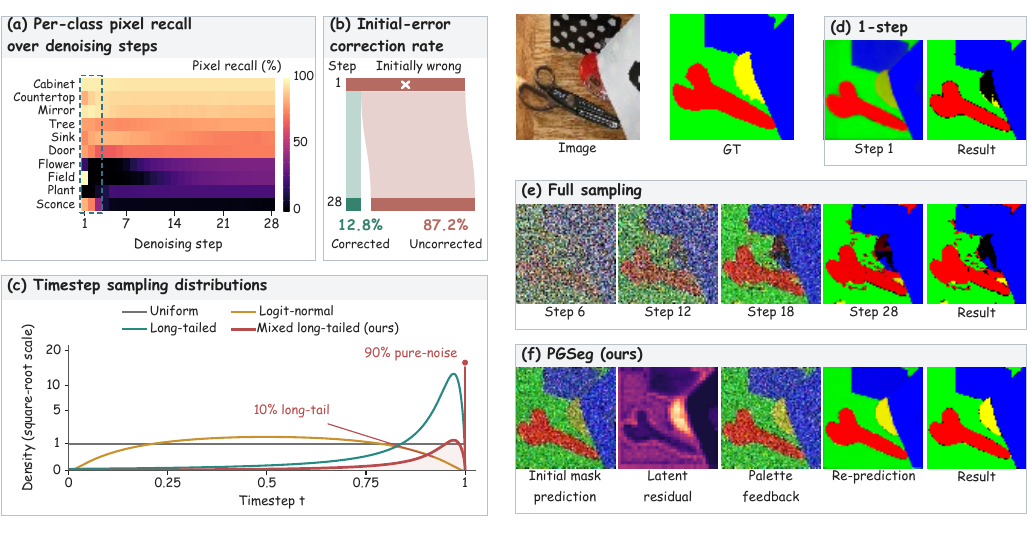}
\caption{Left: \textbf{Mixed long-tailed timestep sampling.}
(a) Per-class pixel recall across 28 decoded endpoint estimates.
(b) Final outcomes of first-step misclassified pixels.
(c) Four timestep samplers; the red stem denotes a 90\% point mass at $t=1$, with schematic height.
Right: \textbf{Sampling trajectories and palette feedback.}
(d--f) 1-step prediction, full sampling (28 steps), and PGSeg on the same input.
Result shows semantic labels decoded by nearest-color matching to the finite RGB palette; black indicates unassigned pixels.}
\label{fig:mixed-noise-sampling}
\end{figure*}

Linear flow matching constructs a noisy state at timestep $t$ by interpolating between a clean latent $z_0$ and Gaussian noise $\epsilon$~\citep{lipman2023flowmatching,liu2023rectifiedflow,sd3}:
\begin{equation}
z_t=(1-t)z_0+t\epsilon,
\label{eq:flow-path}
\end{equation}
Here, $z_0$ is the clean RGB mask latent, $\epsilon\sim\mathcal N(0,I)$, and $t=0$ and $t=1$ denote the clean and pure-noise endpoints, respectively.
During training, the timestep sampling distribution determines how frequently the model is supervised at different noise levels.
GenMask~\citep{yang2026genmask} observes that binary-mask representations are robust to noise and can retain recognizable region structure after noising.
For color-prompted multiclass masks, we further find that the first velocity prediction yields an endpoint estimate that already recovers substantial semantic regions.
Continued denoising does not always improve class predictions and can alter initially correct regions (Fig.~\ref{fig:mixed-noise-sampling}(a)).
Of the pixels assigned an incorrect class at the first step, 12.8\% are corrected by the end of the illustrated trajectories, while 87.2\% remain uncorrected (Fig.~\ref{fig:mixed-noise-sampling}(b)).

Based on these observations, we introduce mixed long-tailed timestep sampling by combining a long-tailed distribution with the pure-noise endpoint (Fig.~\ref{fig:mixed-noise-sampling}(c)).
For the long-tailed component, we transform $r\sim\mathcal U(0,1)$ into a timestep
\begin{equation}
t=1-a\sqrt{\frac{r}{1+a^2-r}},
\label{eq:noise-long-tail}
\end{equation}
where $a>0$ controls the distribution shape, with smaller values concentrating timesteps closer to the high-noise endpoint; we denote the resulting distribution by $\mathcal Q_{\mathrm{LT}}$.
We mix it with the pure-noise endpoint:
\begin{equation}
t\sim(1-\pi)\mathcal Q_{\mathrm{LT}}+\pi\delta_1,
\label{eq:noise-mixture}
\end{equation}
where $\pi$ is the pure-noise probability and $\delta_1$ is a point mass at $t=1$; thus, we set $t=1$ with probability $\pi$ and otherwise sample $t$ from the long-tailed distribution in Eq.~\ref{eq:noise-long-tail}.
Pure-noise samples directly supervise initial mask prediction, while the long-tailed component extends supervision to nearby high-noise states.

\FloatBarrier

Given the noisy mask and conditions, the velocity predictor $v_\psi$ outputs $\hat v_t=v_\psi(z_0^x,z_t,t;c,u)$.
We optimize $\psi$ against the target velocity $v_{\mathrm{GT}}=\epsilon-z_0$ using the flow-matching loss
\begin{equation}
\mathcal L_{\mathrm{seg}}
=\frac{1}{d}\mathbb E\!\left[
\left\|\hat v_t-v_{\mathrm{GT}}\right\|_2^2
\right],
\label{eq:segmentation-loss}
\end{equation}
where $d$ counts the elements in one mask latent; $\mathbb E$ averages over training samples, timesteps, and Gaussian noise.
At $t=1$, velocity matching is equivalent to supervising the first clean latent estimate $\epsilon-\hat v_1$.

\subsection{Palette-guided few-step inference}
\label{sec:inference}
The training described above enables the model to form an initial segmentation from pure noise.
However, few-step sampling leaves weak color responses and unassigned regions (Fig.~\ref{fig:mixed-noise-sampling}(d)).
We therefore introduce palette-guided few-step inference, which consists of initial mask prediction followed by palette-guided refinement.

Following DiGSeg~\citep{wang2026digseg}, an image-level classifier scores the candidate vocabulary $\mathcal V$, and thresholding yields the requested classes $\mathcal C=\hat{\mathcal C}=g(x;\mathcal V)$.
We divide $\mathcal C$ into requests of at most $K_{\max}$ classes and construct a color prompt $u$ for each.
The assigned colors and black form the request palette $\mathcal B\subseteq\mathcal P$.
We recover class labels from the generated RGB masks using the finite RGB palette $\mathcal P$ and merge them into the final segmentation map $\hat Y$.

For initial mask prediction, we start from $z_1=\epsilon$ for each request and predict the first velocity $\hat v_1=v_\psi(z_0^x,z_1,1;c,u)$ under fixed image and text conditions.
The same prediction gives an intermediate state and an initial clean endpoint estimate (Fig.~\ref{fig:overview}(c)):
\begin{equation}
\begin{aligned}
z_s &= z_1-(1-s)\hat v_1,\\
\hat z_0 &= z_1-\hat v_1,
\end{aligned}
\label{eq:initial-estimates}
\end{equation}
where $s\in(0,1)$ is the intermediate timestep, and update lengths $1-s$ and $s$ span the noise-to-clean interval.
We also test the boundary case $s=1$ in the ablation, where $z_s=z_1$ and feedback is applied directly to the initial noise state.
We retain $z_s$ for subsequent refinement and use $\hat z_0$ to obtain an RGB prediction for color correction.

To correct this endpoint estimate, we decode $m_{\mathrm{raw}}=D(\hat z_0)$ using the pretrained VAE decoder $D$.
We then apply color correction with the request palette $\mathcal B$, obtaining $m_{\mathrm{corr}}=Q_{\mathcal B}(m_{\mathrm{raw}})$.
At each pixel, $Q_{\mathcal B}$ selects the nearest palette color by Euclidean distance in RGB space.
Nonblack matches replace the pixel value to strengthen existing color responses; black matches retain the continuous RGB value to preserve weak responses.
We re-encode both RGB masks with the same VAE encoder $E$ and compute the latent residual
\begin{equation}
\Delta=E(m_{\mathrm{corr}})-E(m_{\mathrm{raw}}).
\label{eq:palette-residual}
\end{equation}
By re-encoding both masks, the difference captures the effect of color correction in the encoded space, rather than including the shift between $\hat z_0$ and its VAE reconstruction.

We add the residual to the retained intermediate state to obtain the feedback-updated state $z_s^+$.
Feedback-guided re-prediction then estimates $\hat v_s=v_\psi(z_0^x,z_s^+,s;c,u)$ under the same image and text conditions and advances to the clean endpoint, yielding the final mask latent $z_0$:
\begin{equation}
\begin{aligned}
z_s^+ &= z_s+\lambda\Delta,\\
z_0 &= z_s^+-s\hat v_s,
\end{aligned}
\label{eq:palette-residual-sampling}
\end{equation}
where $+$ denotes the state after feedback and $\lambda$ controls the residual strength.
Decoding yields the final RGB mask $\hat m=D(z_0)$.
Palette feedback strengthens weak color responses, allowing feedback-guided re-prediction to restore region coverage while retaining the efficiency of two-step inference (Fig.~\ref{fig:mixed-noise-sampling}(f)).

\section{Experiments}
\label{sec:experiments}

\setlength{\textfloatsep}{10pt plus 2pt minus 2pt}
\setlength{\floatsep}{6pt plus 2pt minus 2pt}
\setcounter{topnumber}{1}
\setcounter{dbltopnumber}{1}
\setcounter{totalnumber}{5}
\setlength{\dbltextfloatsep}{8pt plus 2pt minus 2pt}

\begin{table*}[!t]
\centering
\captionsetup{skip=5pt}
\caption{(a) \textbf{Semantic segmentation.} Train indicates task-specific training beyond foundation-model pretraining.
(b) \textbf{Open-vocabulary semantic segmentation.} Training datasets are those used for task-specific training.
Results are reported as mIoU (\%, $\uparrow$). Discriminative results serve as references.
Diffusion-based methods are ranked together per dataset, with the best results in \textbf{bold} and the second-best \underline{underlined}.}
\label{tab:main-results}
\label{tab:things}
\label{tab:transfer-open-vocabulary}
\label{tab:things-stuff}
\label{tab:generalization}
\noindent\begin{minipage}[t]{0.43\textwidth}
\vspace{0pt}
{\fontsize{8.7}{10.2}\selectfont\textbf{(a) Semantic segmentation}\par}\vspace{4pt}
\fontsize{7.2}{8.6}\selectfont
\setlength{\tabcolsep}{0pt}
\setlength{\aboverulesep}{1.6pt}\setlength{\belowrulesep}{1.6pt}
\renewcommand{\arraystretch}{1.036}
\begin{tabular*}{\linewidth}{@{}
>{\raggedright\arraybackslash}p{0.323\linewidth}
>{\centering\arraybackslash}p{0.083\linewidth}
*{3}{>{\centering\arraybackslash}p{0.198\linewidth}}@{}}
\toprule
Method & Train & \mbox{COCO-Object} & \mbox{COCO-Stuff} & \mbox{ADE20K} \\
\midrule
\multicolumn{5}{@{}l}{\textit{Discriminative}}\\
TCL + PAMR~\citep{cha2023tcl} & \trainyes & \textcolor{referencegray}{31.60} & \textcolor{referencegray}{22.40} & - \\
ProxyCLIP-H~\citep{lan2024proxyclip} & \trainno & \textcolor{referencegray}{38.60} & \textcolor{referencegray}{26.80} & \textcolor{referencegray}{24.20} \\
CorrCLIP-L~\citep{zhang2025corrclip} & \trainno & \textcolor{referencegray}{49.40} & \textcolor{referencegray}{34.00} & \textcolor{referencegray}{30.70} \\
SegFormer-B5~\citep{xie2021segformer} & \trainyes & - & \textcolor{referencegray}{46.70} & \textcolor{referencegray}{51.00} \\
Mask2Former-R50~\citep{cheng2022maskedbenchmark} & \trainyes & - & \textcolor{referencegray}{46.50} & \textcolor{referencegray}{47.20} \\
SegNeXt-L~\citep{guo2022segnext} & \trainyes & - & \textcolor{referencegray}{46.50} & \textcolor{referencegray}{51.00} \\
SAN-L~\citep{xu2023san} & \trainyes & - & \textcolor{referencegray}{45.78} & - \\
VWFormer-B5~\citep{yan2024vwformer} & \trainyes & - & \textcolor{referencegray}{48.00} & \textcolor{referencegray}{52.00} \\
LRFormer-L~\citep{wu2025lrformer} & \trainyes & - & \textcolor{referencegray}{47.90} & \textcolor{referencegray}{52.60} \\
SegMAN-L~\citep{fu2025segman} & \trainyes & - & \textcolor{referencegray}{48.80} & \textcolor{referencegray}{53.20} \\
OVDiff~\citep{karazija2024ovdiff} & \trainno & \textcolor{referencegray}{34.60} & \textcolor{referencegray}{20.30} & \textcolor{referencegray}{14.10} \\
OVDiff + PAMR~\citep{karazija2024ovdiff} & \trainno & \textcolor{referencegray}{36.20} & - & - \\
FreeDA-L~\citep{barsellotti2024freeda} & \trainno & \textcolor{referencegray}{37.40} & \textcolor{referencegray}{28.80} & \textcolor{referencegray}{23.20} \\
\midrule
\multicolumn{5}{@{}l}{\textit{Attention readout}}\\
DiffSegmenter~\citep{wang2025diffusion} & \trainno & 37.90 & - & - \\
iSeg~\citep{sun2026iseg} & \trainno & 38.40 & - & - \\
InvSeg~\citep{lin2025invseg} & \trainno & 36.00 & - & - \\
CLIPer-L~\citep{sun2025cliper} & \trainno & \underline{44.70} & 30.40 & 25.00 \\
NERVE~\citep{mahatha2026nerve} & \trainno & 43.30 & 28.80 & 24.00 \\
\midrule
\multicolumn{5}{@{}l}{\textit{Direct mask generation}}\\
SemFlow (25-step)~\citep{wang2024semflow} & \trainyes & - & 38.60 & - \\
RLFSeg~\citep{qu2026rlfseg} & \trainyes & - & 39.70 & - \\
DiGSeg-L~\citep{wang2026digseg} & \trainyes & - & \underline{50.80} & \underline{58.60} \\
\textbf{PGSeg (Ours)} & \trainyes & \textbf{66.36} & \textbf{54.41} & \textbf{64.41} \\
\bottomrule
\end{tabular*}

\end{minipage}\hfill\begin{minipage}[t]{0.555\textwidth}
\vspace{0pt}
{\fontsize{8.7}{10.2}\selectfont\textbf{(b) Open-vocabulary semantic segmentation}\par}\vspace{4pt}
\fontsize{7.2}{8.6}\selectfont
\setlength{\tabcolsep}{0pt}
\setlength{\aboverulesep}{1.6pt}\setlength{\belowrulesep}{1.6pt}
\renewcommand{\arraystretch}{1.07744}
\begin{tabular*}{\linewidth}{@{}
>{\raggedright\arraybackslash}p{0.2875\linewidth}
>{\raggedright\arraybackslash}p{0.1855\linewidth}
*{5}{>{\centering\arraybackslash}p{0.1054\linewidth}}@{}}
\toprule
Method & \mbox{Training datasets} & \mbox{A-150} & \mbox{A-847} & \mbox{PC-59} & \mbox{PC-459} & \mbox{City-19} \\
\midrule
\multicolumn{7}{@{}l}{\textit{Discriminative}}\\
ProxyCLIP-H~\citep{lan2024proxyclip} & None & \textcolor{referencegray}{24.20} & \textcolor{referencegray}{11.10} & \textcolor{referencegray}{39.60} & \textcolor{referencegray}{9.80} & \textcolor{referencegray}{42.00} \\
CorrCLIP-L~\citep{zhang2025corrclip} & None & \textcolor{referencegray}{30.70} & \textcolor{referencegray}{13.50} & \textcolor{referencegray}{50.80} & \textcolor{referencegray}{14.40} & \textcolor{referencegray}{51.10} \\
FC-CLIP~\citep{yu2023fcclip} & COCO-Panoptic & \textcolor{referencegray}{34.10} & \textcolor{referencegray}{14.80} & \textcolor{referencegray}{58.40} & \textcolor{referencegray}{18.20} & \textcolor{referencegray}{56.20} \\
OVSeg-L~\citep{liang2023ovseg} & COCO-Stuff & \textcolor{referencegray}{29.60} & \textcolor{referencegray}{9.00} & \textcolor{referencegray}{55.70} & \textcolor{referencegray}{12.40} & - \\
SAN-L~\citep{xu2023san} & COCO-Stuff & \textcolor{referencegray}{32.10} & \textcolor{referencegray}{12.40} & \textcolor{referencegray}{57.70} & \textcolor{referencegray}{15.70} & - \\
EBSeg-L~\citep{shan2024ebseg} & COCO-Stuff & \textcolor{referencegray}{32.80} & \textcolor{referencegray}{13.70} & \textcolor{referencegray}{60.20} & \textcolor{referencegray}{21.00} & - \\
MAFT+-L~\citep{jiao2024maftplus} & COCO-Stuff & \textcolor{referencegray}{36.10} & \textcolor{referencegray}{15.10} & \textcolor{referencegray}{59.40} & \textcolor{referencegray}{21.60} & - \\
Mask-Adapter-L~\citep{li2025maskadapter} & COCO-Stuff & \textcolor{referencegray}{38.20} & \textcolor{referencegray}{16.20} & \textcolor{referencegray}{60.40} & \textcolor{referencegray}{22.70} & \textcolor{referencegray}{37.90} \\
HyperCLIP-L~\citep{peng2025hyperclip} & COCO-Stuff & \textcolor{referencegray}{38.20} & \textcolor{referencegray}{16.30} & \textcolor{referencegray}{64.20} & \textcolor{referencegray}{24.10} & - \\
DPSeg-L~\citep{zhao2025dpseg} & COCO-Stuff & \textcolor{referencegray}{37.10} & \textcolor{referencegray}{15.70} & \textcolor{referencegray}{62.30} & \textcolor{referencegray}{24.10} & - \\
CAT-Seg-L~\citep{cho2024catseg} & COCO-Stuff & \textcolor{referencegray}{37.90} & \textcolor{referencegray}{16.00} & \textcolor{referencegray}{63.30} & \textcolor{referencegray}{23.80} & \textcolor{referencegray}{47.00} \\
SED-L~\citep{xie2024sed} & COCO-Stuff & \textcolor{referencegray}{35.20} & \textcolor{referencegray}{13.90} & \textcolor{referencegray}{60.60} & \textcolor{referencegray}{22.60} & - \\
ESC-Net-L~\citep{lee2025escnet} & COCO-Stuff & \textcolor{referencegray}{41.80} & \textcolor{referencegray}{18.10} & \textcolor{referencegray}{65.60} & \textcolor{referencegray}{27.00} & - \\
FreeDA-L~\citep{barsellotti2024freeda} & None & \textcolor{referencegray}{23.20} & \textcolor{referencegray}{5.30} & \textcolor{referencegray}{43.50} & \textcolor{referencegray}{10.20} & \textcolor{referencegray}{36.70} \\
\midrule
\multicolumn{7}{@{}l}{\textit{Attention readout}}\\
EmerDiff+MaskCLIP~\citep{namekata2024emerdiff} & None & 15.90 & - & 33.20 & 6.54 & 26.50 \\
EmerDiff+TCL~\citep{namekata2024emerdiff} & \mbox{CC3M + CC12M} & 17.40 & - & 35.40 & 6.49 & 23.40 \\
CLIPer-L~\citep{sun2025cliper} & None & 25.00 & 9.40 & 44.60 & 14.70 & \textbf{42.50} \\
ODISE (caption)~\citep{xu2023open} & COCO-Panoptic & 28.70 & 11.00 & 55.30 & 13.80 & - \\
ODISE (label)~\citep{xu2023open} & COCO-Panoptic & 29.90 & 11.10 & 57.30 & 14.50 & - \\
\midrule
\multicolumn{7}{@{}l}{\textit{Direct mask generation}}\\
DiGSeg-L~\citep{wang2026digseg} & COCO-Stuff & \underline{43.20} & \underline{19.90} & \textbf{68.40} & \underline{29.20} & 38.50 \\
\textbf{PGSeg (Ours)} & COCO-Stuff & \textbf{46.69} & \textbf{22.13} & \underline{66.45} & \textbf{35.43} & \underline{42.47} \\
\bottomrule
\end{tabular*}

\end{minipage}
\end{table*}

\subsection{Experimental Setup}
\label{sec:exp-setup}
\paragraph{Datasets and evaluation.}
Semantic segmentation is evaluated on COCO-Object (81 classes, including background)~\citep{lin2014coco} and COCO-Stuff (171 classes)~\citep{caesar2018cocostuff}.
Both use a COCO-Stuff-trained model; ADE20K uses an ADE20K-trained model evaluated over 150 classes~\citep{zhou2019ade20k}.
Open-vocabulary evaluation uses the COCO-Stuff-trained model.
A-150 and A-847 denote the 150 common classes and the full 847-class vocabulary of ADE20K, respectively.
PC-59 and PC-459 use the 59 common classes and the full 459-class vocabulary of PASCAL Context~\citep{mottaghi2014pascalcontext}; City-19 evaluates 19 Cityscapes classes~\citep{cordts2016cityscapes}.
For all benchmarks, we predict candidate classes from the full target vocabulary and report mean intersection over union (mIoU) on the official validation split.
PGSeg and DiGSeg share the same classifiers, so comparisons among diffusion-based methods are controlled; classifier recall ranges from 85.96\% to 98.71\% (Appendix Tab.~\ref{tab:classifier-configurations}).

\paragraph{Implementation details.}
We build PGSeg on FLUX.1-dev~\citep{bfl2024flux1dev}, keeping the backbone, text encoders, and RGB VAE frozen and training only the mask-branch LoRA.
Models are trained at $512\!\times\!512$ resolution for 10,000 updates with an effective batch size of 16, fully connected attention, and mixed long-tailed timestep sampling ($\pi=0.9$, $a=0.05$).
Unless noted otherwise, results use palette-guided few-step inference with at most $K_{\max}=4$ classes per request, $s=0.5$, $\lambda=0.25$, and guidance scale 1; optimizer, learning-rate schedule, captions, classifier configurations, and post-processing are detailed in Appendix~\ref{app:implementation}.

\subsection{Main Results}
\label{sec:quantitative}
\paragraph{Semantic segmentation.}
Tab.~\ref{tab:main-results}(a) reports semantic segmentation results on COCO-Object, COCO-Stuff, and ADE20K.
Trained on COCO-Stuff, PGSeg achieves 66.36 and 54.41 mIoU on COCO-Object and COCO-Stuff, respectively; the ADE20K-trained model achieves 64.41 mIoU.
These results exceed those of the other compared diffusion-based methods on all three benchmarks.
On COCO-Object, PGSeg exceeds CLIPer-L~\citep{sun2025cliper} by 21.66 points; on COCO-Stuff and ADE20K, it exceeds DiGSeg~\citep{wang2026digseg} by 3.61 and 5.81 points, respectively.

\paragraph{Open-vocabulary semantic segmentation.}
Tab.~\ref{tab:main-results}(b) reports results across five target vocabularies, with the segmenter trained only on COCO-Stuff.
PGSeg achieves an average mIoU of 42.63 across the five benchmarks, exceeding DiGSeg by 2.79 points and outperforming it on four benchmarks.
DiGSeg remains stronger on PC-59 (68.40 vs.~66.45), where its per-class binary masks suit a compact 59-class vocabulary; on the 459-class vocabulary of the same dataset, PGSeg reaches 35.43 mIoU, 6.23 points above DiGSeg.
On the expanded A-847 vocabulary, PGSeg reaches 22.13 mIoU, 2.23 points above DiGSeg.
These gains show that mask generation learned on COCO-Stuff transfers to larger target vocabularies.

\setcounter{figure}{4}
\begin{figure*}[t]
\centering
\begin{minipage}[b]{.408\textwidth}
  \centering
  \includegraphics[width=\linewidth,trim=-3bp 22bp 0bp 0bp,clip]{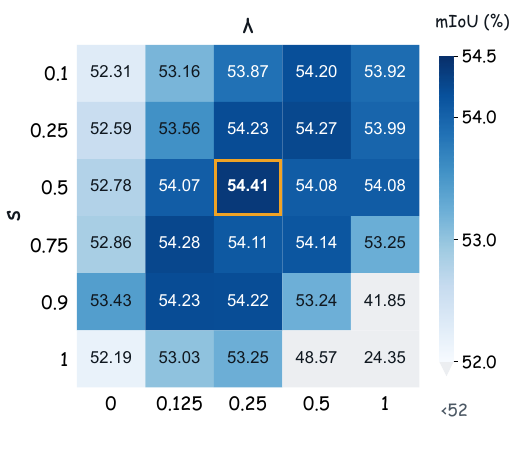}\\[1pt]
  \raisebox{-4bp}[6.66553pt][2.41136pt]{%
    \includegraphics[width=197.28052pt]{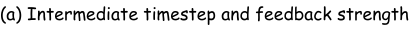}}
\end{minipage}\hfill
\begin{minipage}[b]{.578\textwidth}
  \centering
  \includegraphics[width=\linewidth,trim=0bp 26bp 0bp 0bp,clip]{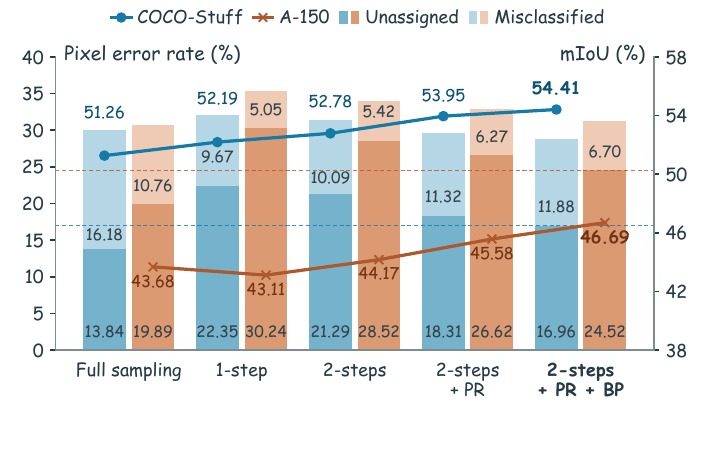}\\[1pt]
  \raisebox{-4bp}[6.67798pt][2.41136pt]{%
    \includegraphics[width=92.33789pt]{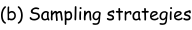}}
\end{minipage}
\caption{\textbf{Palette-guided inference.} (a) COCO-Stuff mIoU across $s$ and $\lambda$; the orange outline marks the best tested setting. (b) Pixel error rates (bars) and mIoU (lines) of the COCO-Stuff-trained model. PR (palette residual) and BP (black preservation) are added cumulatively to two-step sampling. Full sampling uses 28 steps; dashed lines mark PGSeg's unassigned rates.}
\label{fig:inference-parameters}
\end{figure*}
\suppressfloats[t]
\begin{table}[t]
\centering
\captionsetup{skip=3pt}
\caption{\textbf{Training ablations.} mIoU (\%, $\uparrow$) on COCO-Stuff. (a) Timestep sampling; $\pi$ denotes the pure-noise probability. (b) Attention masks: Full allows all connections; Causal uses bidirectional image--mask attention and causal text-group connections; Mask-isolated permits only condition-to-mask interaction.}
\label{tab:pgseg-ablations}
\label{tab:training-ablations}
\label{tab:noise}
\label{tab:noise-seeds}
\label{tab:attention-screen}
\footnotesize
\setlength{\tabcolsep}{2pt}
\renewcommand{\arraystretch}{1.02}
\begin{minipage}[t]{0.60\linewidth}
\vspace{0pt}
\centering
\strut(a) Timestep sampling\par\vspace{2pt}\nointerlineskip
\begin{tabular*}{\linewidth}[t]{@{\extracolsep{\fill}}lr@{}}
\toprule
Sampling policy & mIoU $\uparrow$ \\
\midrule
Uniform & 34.62 \\
Logit-normal & 3.09 \\
Long-tailed ($\pi=0$) & 45.89 \\
Mixed long-tailed ($\pi=0.5$) & 51.71 \\
Mixed long-tailed ($\pi=0.9$) & \textbf{52.79} \\
Pure noise ($\pi=1$) & 51.97 \\
\bottomrule
\end{tabular*}
\end{minipage}\hfill%
\begin{minipage}[t]{0.37\linewidth}
\vspace{0pt}
\centering
\strut(b) Attention mask\par\vspace{2pt}\nointerlineskip
\begingroup
\setlength{\tabcolsep}{2pt}
\newcommand{\attentionrowheight}{\rule[-\dimexpr1.53\dp\strutbox+0.51\ht\strutbox\relax]{0pt}{\dimexpr2.04\ht\strutbox+2.04\dp\strutbox\relax}}
\begin{tabular*}{\linewidth}{@{\extracolsep{\fill}}lr@{}}
\toprule
Configuration & mIoU $\uparrow$ \\
\midrule
\attentionrowheight{}Full & \textbf{52.79} \\
\attentionrowheight{}Causal & 50.25 \\
\attentionrowheight{}Mask-isolated & 49.91 \\
\bottomrule
\end{tabular*}
\endgroup
\end{minipage}
\end{table}

\begin{table}[t]
\centering
\captionsetup{skip=3pt}
\caption{\textbf{Single-image inference efficiency.} mIoU, mean latency, and floating-point operations (FLOPs) on COCO-Stuff; relative time is normalized to PGSeg.}
\label{tab:speed}
\footnotesize
\setlength{\tabcolsep}{1.5pt}
\begin{tabular*}{\linewidth}{@{\extracolsep{\fill}}lrrrr@{}}
\toprule
Method & mIoU$\uparrow$ & Time (s)$\downarrow$ & FLOPs ($10^{12}$)$\downarrow$ & Rel. time$\downarrow$ \\
\midrule
DiGSeg~\citep{wang2026digseg} & 50.80 & 6.84 & 333.88 & $1.26\times$ \\
SenseNova-Vision~\citep{han2026sensenovavision} & 53.68 & 44.30 & 1510.19 & $8.16\times$ \\
\midrule
Full sampling (28 steps) & 51.26 & 64.16 & 2731.69 & $11.82\times$ \\
PGSeg & \textbf{54.41} & \textbf{5.43} & \textbf{224.70} & $\mathbf{1.00}\times$ \\
\bottomrule
\end{tabular*}
\end{table}

\setcounter{figure}{3}
\begin{figure*}[t]
\centering
\includegraphics[width=\textwidth]{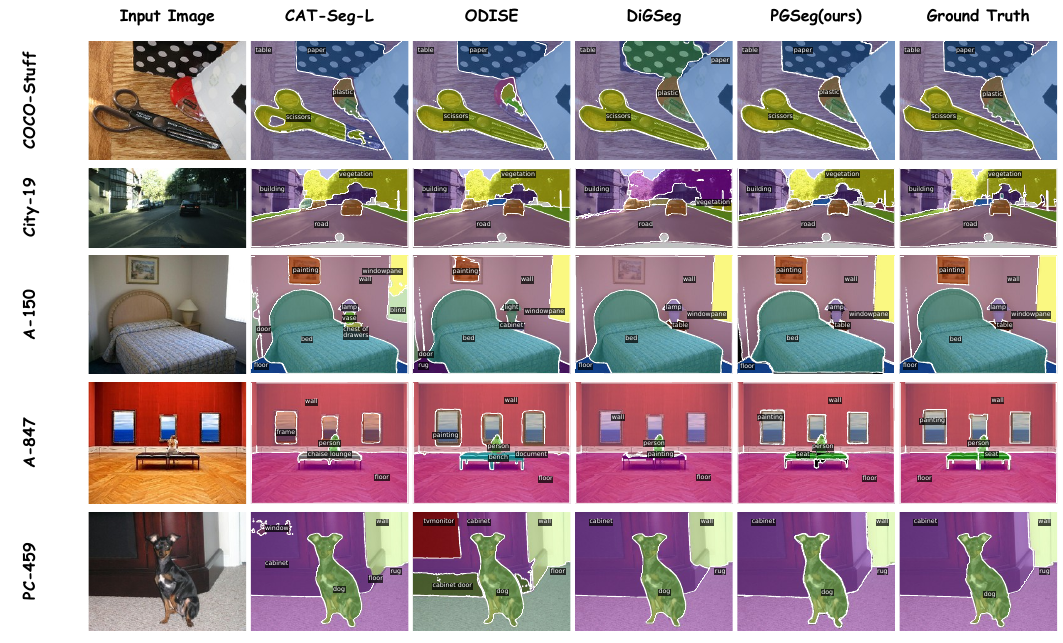}
\caption{\textbf{Qualitative comparison} of semantic and open-vocabulary segmentation across different datasets.}
\label{fig:qualitative-comparison}
\end{figure*}
\setcounter{figure}{5}

\subsection{Ablation Studies}
\label{sec:ablations}
For training ablations, we use batch size 4 and train each model for 10,000 updates with seed 42.
Other training settings follow Sec.~\ref{sec:exp-setup}.
Each varies one factor from the shared reference of fully connected attention and a 90\% pure-noise mixture.
All use the same predicted classes on 5,000 COCO-Stuff validation images and the same palette-guided few-step inference.

\paragraph{Attention mask.}
We compare two restricted configurations against full attention.
Mask-isolated tests whether conditioning tokens benefit from attending to the current mask state.
Causal retains bidirectional image--mask interaction with causal connections between text groups to examine the effect of this restriction on segmentation.
Full attention achieves 52.79 mIoU, exceeding Mask-isolated and Causal by 2.89 and 2.54 points, respectively (Tab.~\ref{tab:attention-screen}(b)).
We therefore use full attention in subsequent experiments.

\paragraph{Mixed long-tailed timestep sampling.}
Tab.~\ref{tab:noise-seeds}(a) shows that allocating more training supervision to the pure-noise endpoint benefits few-step mask generation.
Uniform sampling achieves 34.62 mIoU; mixing 50\% pure-noise samples into the long-tailed distribution raises this to 51.71, and increasing the proportion to 90\% yields 52.79.
Training only on pure noise lowers performance to 51.97.
The mixture improves mIoU over pure-noise-only training by 0.82 points, supporting concentrated endpoint supervision with variation in the training noise level.
Appendix Fig.~\ref{fig:noise-ratio} reports additional mixture ratios.

\paragraph{Intermediate timestep and feedback strength.}
\label{sec:inference-parameters}
We jointly vary $s$ and $\lambda$, holding model weights, input conditions, and initial noise fixed.
Two-step sampling without feedback ($\lambda=0$) is the baseline.
Fig.~\ref{fig:inference-parameters}(a) shows that moderate feedback improves segmentation at each intermediate timestep, with the best tested $\lambda$ decreasing as $s$ increases.
At smaller $s$, the first update reaches a lower-noise state, where stronger feedback reinforces existing color responses.
At larger $s$, the residual enters a state closer to pure noise and precedes a longer second update, making subsequent predictions more susceptible to excessive feedback.
The default configuration ($s=0.5$, $\lambda=0.25$) achieves the best tested mIoU of 54.41 and is used throughout.

\subsection{Why Palette-Guided Refinement Works}
\label{sec:sampling-analysis}
Fig.~\ref{fig:inference-parameters}(b) shows why palette feedback improves segmentation. Full sampling on COCO-Stuff leaves 13.84\% of pixels unassigned and misclassifies 16.18\%. With one or two steps, weak colors can decode to black: unassigned rates rise to 22.35\% and 21.29\%, while misclassification falls to 9.67\% and 10.09\%, respectively. Pixel trajectories show that continued denoising can misclassify unassigned pixels and overwrite correct labels (Appendix Figs.~\ref{fig:rgb-UW} and~\ref{fig:rgb-CW}), explaining why full sampling covers more pixels yet yields lower mIoU than ordinary two-step sampling.

\begingroup\brokenpenalty=10000
Feeding the initial mask's color correction to the intermediate state as a \emph{palette residual} reduces COCO-Stuff's unassigned rate from 21.29\% to 18.31\%. With the palette residual alone, pixels mapped to pure black lose any weak color response; \emph{black preservation} retains their original RGB values for the second prediction. The unassigned rate falls another 1.35 points to 16.96\% while misclassification rises only 0.56 points to 11.88\%, leaving more pixels correctly labeled. PGSeg improves mIoU over ordinary two-step sampling by 1.63 points on COCO-Stuff (95\% CI $[1.41, 1.93]$) and 2.53 points on transfer to A-150. Against full sampling, PGSeg leaves 16.96\% vs.~13.84\% of pixels unassigned but misclassifies 11.88\% vs.~16.18\%, a favorable trade: 54.41 vs.~51.26 mIoU with $11.82\times$ lower latency.
\par\endgroup

\subsection{Inference Efficiency}
\label{sec:inference-efficiency}
Tab.~\ref{tab:speed} compares segmentation accuracy, per-image latency, and FLOPs on COCO-Stuff, on one A40 GPU.
Full sampling shares PGSeg's weights but omits palette feedback.
PGSeg requires 5.43 s per image, yielding $1.26\times$, $8.16\times$, and $11.82\times$ speedups over DiGSeg, SenseNova-Vision, and full sampling, respectively.
It uses $12.16\times$ fewer FLOPs than full sampling.

\Needspace{2\baselineskip}
DiGSeg uses class-specific two-step binary-mask generation and prediction ensembling (eight samples per class), while SenseNova-Vision follows full multi-step denoising.
PGSeg predicts up to four classes per request and needs only two DiT evaluations for each, reducing full-sampling FLOPs by 91.8\%, including feedback's VAE encoding and decoding (protocols in Appendix~\ref{app:efficiency-measurement}).

\subsection{Qualitative Comparison}
\label{sec:qualitative}
Fig.~\ref{fig:qualitative-comparison} illustrates PGSeg's advantage in assigning semantic classes to regions, including cross-dataset cases that apply the pretrained generator under the target vocabulary.
Some ODISE~\citep{xu2023open} and DiGSeg predictions cover the target regions but mix other classes into their interiors or merge adjacent semantic regions.
PGSeg better separates these regions and maintains more consistent class assignments within them.
Two properties account for this: joint multiclass generation assigns one color per pixel in a shared output, so overlapping per-class predictions never require post-hoc arbitration, and palette feedback restores weak color responses before the second prediction, reducing the unassigned regions left by single-pass inference (Sec.~\ref{sec:sampling-analysis}).

\setcounter{topnumber}{3}
\setcounter{dbltopnumber}{2}

\section{Conclusion}
\looseness=1
We have presented PGSeg, a color-prompted generative segmentation framework that uses a finite RGB palette both to specify target categories and to verify intermediate predictions.
PGSeg combines mask-branch LoRA fine-tuning, mixed long-tailed timestep sampling, and two-step palette-guided inference, preserving early semantic structure while recovering region coverage without multi-step error accumulation.
Across standard semantic and open-vocabulary benchmarks, PGSeg achieves state-of-the-art accuracy among diffusion-based methods with substantial speedups over prior generative baselines.
Addressing the occasional reinforcement of early color errors and extending verifiable palette feedback to instance-level or video segmentation remain promising directions \mbox{for future work.}

\flushbottom
\section*{Acknowledgments}
This research was supported by the Fund of the National Natural Science Foundation of China (Grant No.~62576177), Shenzhen Science and Technology Program (QNXMB20250701090801002, JCYJ20250604184027034, JCYJ20240813114237048), Guangdong Basic and Applied Basic Research Foundation (2026A1515011435), the Fundamental Research Funds for the Central Universities (070-63263247), Youth Interdisciplinary Research Project of Nankai University (Grant No.~NKQNJC202620), and the Tianjin Key Laboratory of Visual Computing and Intelligent Perception (VCIP).
Additional support was provided by the ``Science and Technology Yongjiang 2035'' key technology breakthrough plan project (2025Z053), Chinese government-guided local science and technology development fund projects (scientific and technological achievement transfer and transformation projects) (254Z0102G), and the National Science Fund of China (Grant No.~62361166670).
Computation is supported by the Supercomputing Center of Nankai University (NKSC).

\section*{LLM Usage Statement}
OpenAI Codex was used to assist with manuscript drafting and language revision, \LaTeX{} formatting, preparation of analysis figures and literature-comparison tables, and consistency checks of references and reported results.
The authors verified all citations, numerical results, scientific claims, and final content and take full responsibility for the manuscript.

\FloatBarrier
{\small
\bibliographystyle{ieeenat_fullname}
\bibliography{references,comparison_references,references_zh_additions,references_zh_benchmarks,references_verified_additions}
}
\clearpage
\appendix
\setcounter{page}{1}
\renewcommand{\thepage}{S\arabic{page}}
\maketitlesupplementary
\numberwithin{figure}{section}
\numberwithin{table}{section}
\numberwithin{equation}{section}
\renewcommand{\theequation}{\thesection\arabic{equation}}
\renewcommand{\theHequation}{appendix.\thesection.\arabic{equation}}
\renewcommand{\thefigure}{\thesection\arabic{figure}}
\renewcommand{\thetable}{\thesection\arabic{table}}
\renewcommand{\theHfigure}{appendix.\thesection.\arabic{figure}}
\renewcommand{\theHtable}{appendix.\thesection.\arabic{table}}

\begingroup
\setlength{\textfloatsep}{5pt plus 1pt minus 1pt}
\setlength{\floatsep}{4pt plus 1pt minus 1pt}
\setlength{\intextsep}{3pt plus 1pt minus 1pt}
\captionsetup{skip=3pt}

\raggedbottom
\newcommand{\appendixTable}[2][H]{%
  \begingroup\let\appendixSavedTable\table
  \renewcommand{\table}[1][]{\appendixSavedTable[#1]}%
  \captionsetup{hypcap=false}\input{#2}\endgroup}
\newcommand{\appendixAlgorithmBox}[2]{%
  \sbox{#1}{\begin{minipage}{\columnwidth}
    \let\appendixSavedAlgorithm\pgsegalgorithm
    \renewcommand{\pgsegalgorithm}[1][]{\appendixSavedAlgorithm[H]}%
    \ifx#1\appendixTrainCode
      \expandafter\let\expandafter\appendixSavedLine\csname\string\pgsegLine\endcsname
      \renewcommand{\pgsegLine}[2][0]{\appendixSavedLine[##1]{##2}\vspace{-1.3pt}}%
      \let\appendixSavedCode\pgsegcode
      \renewcommand{\pgsegcode}{\appendixSavedCode\fontsize{9}{10.6}\selectfont}%
    \fi
    \captionsetup{hypcap=false}\input{#2}
  \end{minipage}}}
\newcommand{\appendixObjectGap}{\par\addvspace{8pt}}
\newsavebox{\appendixTrainCode}
\newsavebox{\appendixInferenceCode}

\section{Implementation and Evaluation Details}
\label{app:implementation}
{\nolinenumbers\appendixTable[!t]{tables/en/training_settings}}
Training and inference use color prompts $u$ to specify the requested classes and their output colors.
For example, a two-class request is \emph{``Generate a segmentation visualization image. Color the person red. Color the sky blue. Color everything else black.''}
Each requested class contributes one ``Color the \{class\} \{color\}.'' clause.
Tab.~\ref{tab:rgb-palette} lists the shared finite RGB palette $\mathcal P$; the assigned foreground colors and black form the request palette $\mathcal B\subseteq\mathcal P$.
\appendixTable{tables/en/palette}

\appendixAlgorithmBox{\appendixTrainCode}{algorithms/en/training}
\appendixAlgorithmBox{\appendixInferenceCode}{algorithms/en/inference}

\subsection{Segmentation Training}
Algorithm~\ref{alg:pgseg-training} summarizes training.
Each image yields requests that together cover its annotated classes, with at most four classes per request.
Class order and foreground colors are randomized, and regions outside the request are black.
The frozen VAE encodes the image and target RGB mask.
Mixed long-tailed timestep sampling constructs the noisy mask, and velocity matching updates only the mask-branch LoRA.

\newpage
\appendixTable{tables/en/classifier_settings}
Tab.~\ref{tab:training-configurations} summarizes the COCO-Stuff and ADE20K training configurations.
Both models start from pretrained FLUX.1-dev with newly initialized mask-branch LoRA parameters; the backbone, text encoders, and RGB VAE remain frozen.
Each model uses only its corresponding dataset's training split.
Training ablations use batch size four and otherwise follow the same configuration, varying only the factor under study.

\subsection{Classifiers}
Tab.~\ref{tab:classifier-configurations} summarizes the classifier configurations and candidate-class statistics.
For all datasets except City-19, we reuse the classifier weights released by DiGSeg~\citep{wang2026digseg}.
For City-19, we initialize ConvNeXt-Tiny~\citep{liu2022convnext} with ImageNet-1K pretrained weights and fine-tune it for 640 updates on the Cityscapes training split.

At inference, each image is resized to $384\!\times\!384$ and normalized using ImageNet statistics before classification.
The classifier outputs confidence scores for all classes in the complete evaluation vocabulary.
We retain classes with scores at least $\tau$; if none reaches the threshold, we retain the highest-scoring class.
The selected classes are then converted into color prompts for segmentation-mask generation.
\subsection{Palette-guided few-step inference}
\label{app:mask-decoding}
Algorithm~\ref{alg:pgseg-inference} summarizes PGSeg inference.
Predicted classes are grouped into requests of at most four classes, assigned red, blue, yellow, and green in order (Tab.~\ref{tab:rgb-palette}).
The first velocity prediction gives an intermediate state and a clean endpoint estimate.
Palette correction operates on the decoded endpoint, and the re-encoding residual updates the intermediate state before the second prediction.
Feedback uses the request palette $\mathcal B$, while final decoding matches generated RGB values to the finite RGB palette $\mathcal P$ using $L_2$ distance.

\clearpage
{\nolinenumbers\noindent\usebox{\appendixTrainCode}\par}
\vspace{5pt}
Black and colors absent from the request leave a pixel unassigned.
At each pixel $p$, we retain the valid request prediction with the smallest $L_1$ color distance; different pixels can select different requests.
\subsection{Segmentation Evaluation Metrics}
\label{app:segmentation-metrics}
We evaluate on the official validation splits, excluding pixels with ignored ground-truth labels.
For each evaluated class $k$, let $\mathrm{TP}_k$, $\mathrm{FP}_k$, and $\mathrm{FN}_k$ denote true positives, false positives, and false negatives.
Dataset-level mIoU uses counts accumulated over the complete validation set, rather than averaging image-level IoUs.
For $N$ evaluated classes, mIoU and pixel accuracy (Pixel acc.) are
\begin{align}
\mathrm{mIoU}&=\frac{1}{N}\sum_{k=1}^{N}
\frac{\mathrm{TP}_k}{\mathrm{TP}_k+\mathrm{FP}_k+\mathrm{FN}_k},
\label{eq:supp-miou}\\
\mathrm{Pixel\ acc.}&=\frac{\sum_k\mathrm{TP}_k}{\sum_k(\mathrm{TP}_k+\mathrm{FN}_k)}.
\label{eq:supp-pixel-accuracy}
\end{align}
Per-class pixel recall is $\mathrm{TP}_k/(\mathrm{TP}_k+\mathrm{FN}_k)$.
Unassigned predictions on valid pixels contribute false negatives for their ground-truth classes.
Unassigned and misclassified rates both use the number of valid pixels as the denominator; misclassified pixels have an assigned but incorrect class.
Metrics in individual-image visualizations are computed on the displayed image.
All these metrics are reported as percentages.
\subsection{Efficiency Measurement}
\label{app:efficiency-measurement}
Single-image measurements in Tab.~\ref{tab:speed} of the main~paper use one A40 GPU per worker and $512\!\times\!512$ inputs.
The table reports mean per-image inference time for PGSeg, full sampling, DiGSeg, and SenseNova-Vision on their respective COCO-Stuff validation images.

\newpage
{\nolinenumbers\noindent\usebox{\appendixInferenceCode}\par}
\vspace{3pt}
Latency includes preprocessing, all class requests, first-use text encoding, VAE operations, and label decoding, excluding model loading, warmup, disk I/O, accuracy evaluation, and class recognition.
DiGSeg uses two-step DDIM sampling with eight ensembled samples per class; SenseNova-Vision follows its official inference pipeline, including caption generation, with 49 Euler updates and 98 denoiser evaluations under classifier-free guidance (CFG).

FLOPs count matrix multiplication, convolution, and attention across all requests, with two operations per multiply--accumulate.
Normalization, activations, softmax, other elementwise operations, and CPU processing are excluded.
\section{Mixed Long-Tailed Timestep Sampling}
\label{app:noise-ratio}
Tab.~\ref{tab:timestep-inference} extends the training-noise comparison to plain two-step and full 28-step sampling.
Training follows Sec.~\ref{sec:ablations} of the main~paper. Inference protocols within each row share weights and predicted classes.
Uniform sampling draws $t\sim\mathcal U(0,1)$; logit-normal uses $t=\operatorname{sigmoid}(\eta)$ with $\eta\sim\mathcal N(0,1)$.
Under plain two-step inference, mIoU rises from 44.42 with long-tailed sampling to 51.13 with mixed sampling ($\pi=0.9$), but falls to 49.33 under pure-noise-only training.

\clearpage
\begingroup
\setlength{\textfloatsep}{8pt plus 1pt minus 1pt}
\setlength{\floatsep}{8pt plus 1pt minus 1pt}
{\nolinenumbers
\noindent\begin{minipage}{\columnwidth}
\centering
\captionsetup{hypcap=false,skip=3pt}
\centering
\captionof{table}{\textbf{Timestep sampling under full and few-step inference.} COCO-Stuff mIoU (\%, $\uparrow$). Plain two-step and 28-step sampling omit palette feedback.}
\label{tab:timestep-inference}
\footnotesize
\setlength{\tabcolsep}{2pt}
\begin{tabular*}{\linewidth}{@{\extracolsep{\fill}}lrrr@{}}
\toprule
Sampling policy & Plain 2-step & 28-step & PGSeg \\
\midrule
Uniform & 32.95 & 35.71 & 34.62 \\
Logit-normal & 2.36 & 10.36 & 3.09 \\
Long-tailed ($\pi=0$) & 44.42 & 44.41 & 45.89 \\
Mixed long-tailed ($\pi=0.5$) & 50.28 & 48.67 & 51.71 \\
Mixed long-tailed ($\pi=0.9$) & \textbf{51.13} & \textbf{48.99} & \textbf{52.79} \\
Pure noise ($\pi=1$) & 49.33 & 12.17 & 51.97 \\
\bottomrule
\end{tabular*}

\end{minipage}\par}
\appendixObjectGap
{\nolinenumbers
\noindent\begin{minipage}{\columnwidth}
\centering
\captionsetup{hypcap=false,skip=3pt}
\includegraphics[width=0.76\linewidth]{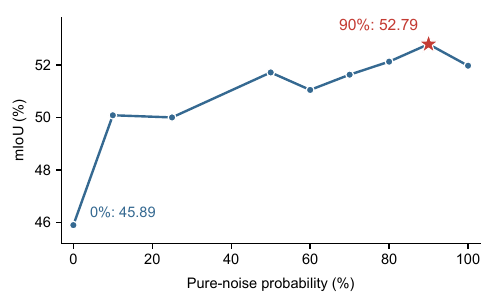}
\captionof{figure}{\textbf{Effect of pure-noise probability.}}
\label{fig:noise-ratio}
\end{minipage}\par}
\appendixObjectGap

This matches the PGSeg trend: concentrated endpoint supervision benefits segmentation, while noise-level variation brings further gains.

Full 28-step sampling shows the same trend.
Long-tailed sampling achieves 44.41 mIoU, above uniform and logit-normal, supporting its utility for full sampling.
The mixture peaks at 48.99 for $\pi=0.9$, whereas pure-noise-only training yields just 12.17.
This drop highlights the long-tailed component's role: extending supervision from the isolated pure-noise endpoint to nearby high-noise states supports subsequent denoising.
Concentrated endpoint supervision and noise-level variation thus also complement each other under full sampling.

All tested mixtures in Fig.~\ref{fig:noise-ratio} outperform long-tailed sampling alone.
mIoU rises overall from 45.89 to 52.79 at 90\% pure noise, then falls to 51.97 at 100\%.
The sweep favors pure-noise endpoint supervision with a small long-tailed share.

\section{Oracle-Class Segmentation}
\label{sec:known-classes}
\label{app:known-classes}
To evaluate mask prediction independently of the classifier, we use each image's GT-present class names as input.
PGSeg uses the COCO-Stuff-trained 10,000-update checkpoint and standard two-step palette-guided inference.
Tab.~\ref{tab:known-classes} compares PGSeg with attention-readout methods that also use GT-present class names; their results are reported by Seg4Diff.
PGSeg achieves the highest mIoU on PC-59, A-150, and City-19.
Compared with Seg4Diff using the same FLUX.1-dev backbone, PGSeg improves mIoU by 30.29, 25.20, and 33.72 points, respectively.
These results demonstrate PGSeg's ability to accurately predict multiclass masks when target classes are given.
\par
\newpage
{\nolinenumbers\begin{table}[!t]
\centering
\captionsetup{skip=3pt,hypcap=false}
\caption{\textbf{Oracle-class segmentation.} mIoU (\%, $\uparrow$). Prior results are reported by Seg4Diff~\citep{kim2026seg4diff}.}
\label{tab:known-classes}
\footnotesize
\setlength{\tabcolsep}{1.5pt}
\renewcommand{\arraystretch}{1.04}
\begin{tabular*}{\linewidth}{@{\extracolsep{\fill}}lcrrr@{}}
\toprule
Method & Train & PC-59 & A-150 & City-19 \\
\midrule
\multicolumn{5}{@{}l}{\textit{Attention readout}}\\
DiffSegmenter~\citep{wang2025diffusion} & \trainno & 45.90 & 24.20 & 12.40 \\
iSeg~\citep{sun2026iseg} & \trainno & 39.20 & 24.20 & 24.80 \\
Seg4Diff (SD3) & \trainno & 49.00 & 34.20 & 26.50 \\
Seg4Diff (SD3.5) & \trainno & 43.40 & 30.70 & 23.80 \\
Seg4Diff (FLUX.1-dev) & \trainno & 38.20 & 23.90 & 17.10 \\
Seg4Diff+MAGNET (SA-1B) & \trainyes & 49.10 & 34.70 & 25.40 \\
Seg4Diff+MAGNET (COCO) & \trainyes & 51.20 & 35.20 & 26.00 \\
\midrule
\multicolumn{5}{@{}l}{\textit{Direct mask generation}}\\
\textbf{PGSeg (Ours)} & \trainyes & \textbf{68.49} & \textbf{49.10} & \textbf{50.82} \\
\bottomrule
\end{tabular*}
\end{table}
}

\section{Analysis of Palette-Guided Refinement}
\label{app:refinement-analysis}
\subsection{Additional Sampling Comparison Results}
We extend the COCO-Stuff and A-150 comparisons in Fig.~\ref{fig:inference-parameters}(b) of the main~paper to additional benchmarks, examining the trade-off between unassigned and misclassified pixels and the resulting mIoU.
Variants share the same checkpoint, predicted classes, request groups, and initial noise within each benchmark.
Two-step variants use $s=0.5$; feedback uses $\lambda=0.25$.
ADE20K semantic segmentation uses the ADE20K-trained checkpoint; open-vocabulary evaluation uses the COCO-Stuff-trained checkpoint.

{\nolinenumbers
\begin{figure}[!t]
\centering
\captionsetup{hypcap=false,skip=3pt}
\includegraphics[width=0.94\linewidth]{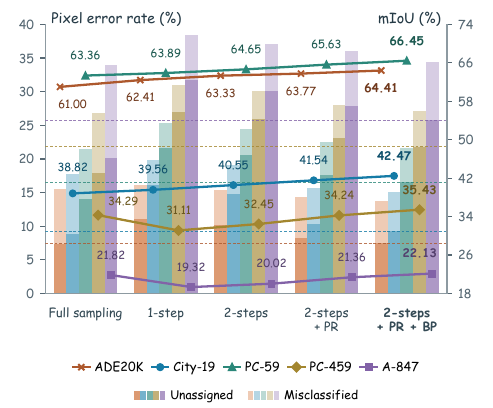}
\caption{\textbf{Additional sampling comparisons.} Pixel error rates (bars) and mIoU (lines) on five additional benchmarks. PR (palette residual) and BP (black preservation) are added cumulatively to two-step sampling. Full sampling uses 28 steps; dashed lines mark PGSeg's unassigned rates.}
\label{fig:additional-sampling}
\end{figure}}

Across the five benchmarks, PGSeg reduces unassigned predictions and improves mIoU over ordinary two-step sampling, while misclassification increases.
Gains range from 1.07 points on ADE20K (95\% paired-image bootstrap interval $[0.77,1.42]$, from 2,000 resamples) to 2.97 points on PC-459.
\clearpage
\endgroup
\twocolumn[{\begin{minipage}{\textwidth}
\centering
\captionsetup{skip=3pt,hypcap=false}
\includegraphics[width=0.89\textwidth]{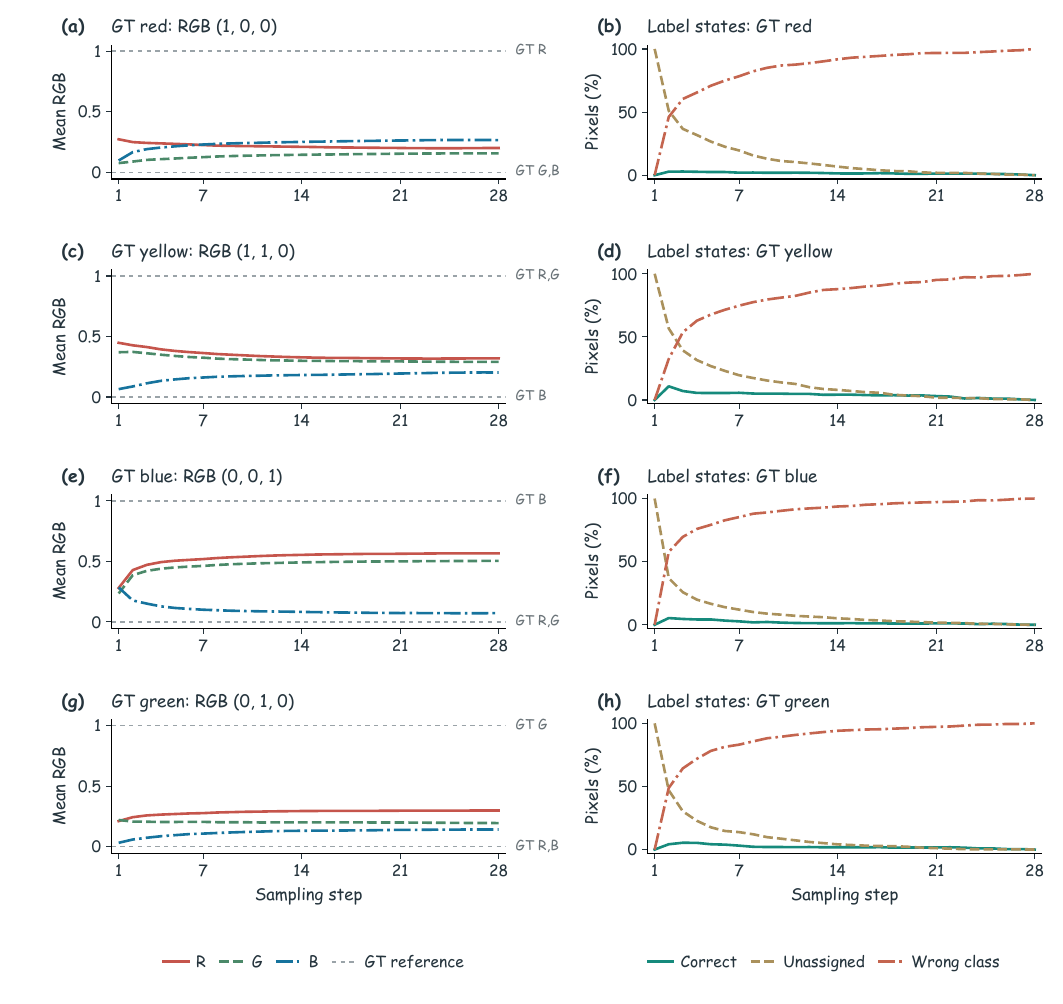}
\captionof{figure}{\textbf{Mean trajectories from unassigned to wrong-class predictions.} Each row follows 1,000 randomly sampled pixels of one GT color from the fixed 100-image COCO-Stuff cohort, initially unassigned and misclassified after full sampling. Left: mean decoded RGB in the fixed request containing the GT class; dashed lines mark GT levels (0 and 1). Right: proportions of merged label states over the same 28 updates.}
\label{fig:rgb-UW}
\end{minipage}\vspace{9pt}}]
\subsection{Feedback Controls}
On each of COCO-Stuff and ADE20K, we evaluate all variants on the same 100 validation images using the corresponding 10,000-update checkpoint.
All variants share predicted classes, request groups, and initial noise within each dataset.
Two-step variants use $s=0.5$ and $\lambda=0.25$.
For each comparison, we draw 2,000 paired image bootstrap resamples with replacement and recompute dataset-level mIoU from summed per-image confusion counts.
The 2.5th and 97.5th percentiles of the paired differences define the 95\% confidence intervals.

\newpage
\noindent\textbf{Direct RGB snapping} applies palette correction with black preservation to the initial RGB estimate and uses the corrected mask as the output.
With latent feedback and a second prediction, PGSeg improves mIoU over this control by 0.87 points on COCO-Stuff (95\% CI $[0.08, 1.63]$) and 2.11 points on ADE20K (95\% CI $[1.31, 3.17]$).

\textbf{VAE roundtrip} retains latent feedback and the second prediction, using the VAE reconstruction shift as the feedback signal.
Using the palette residual yields gains of 2.86 mIoU points on COCO-Stuff (95\% CI $[1.71, 3.47]$) and 1.04 points on ADE20K (95\% CI $[0.19, 1.54]$) over this control.
\endgroup

\clearpage
\twocolumn[{\begin{minipage}{\textwidth}
\centering
\captionsetup{skip=3pt,hypcap=false}
\includegraphics[width=0.93\textwidth]{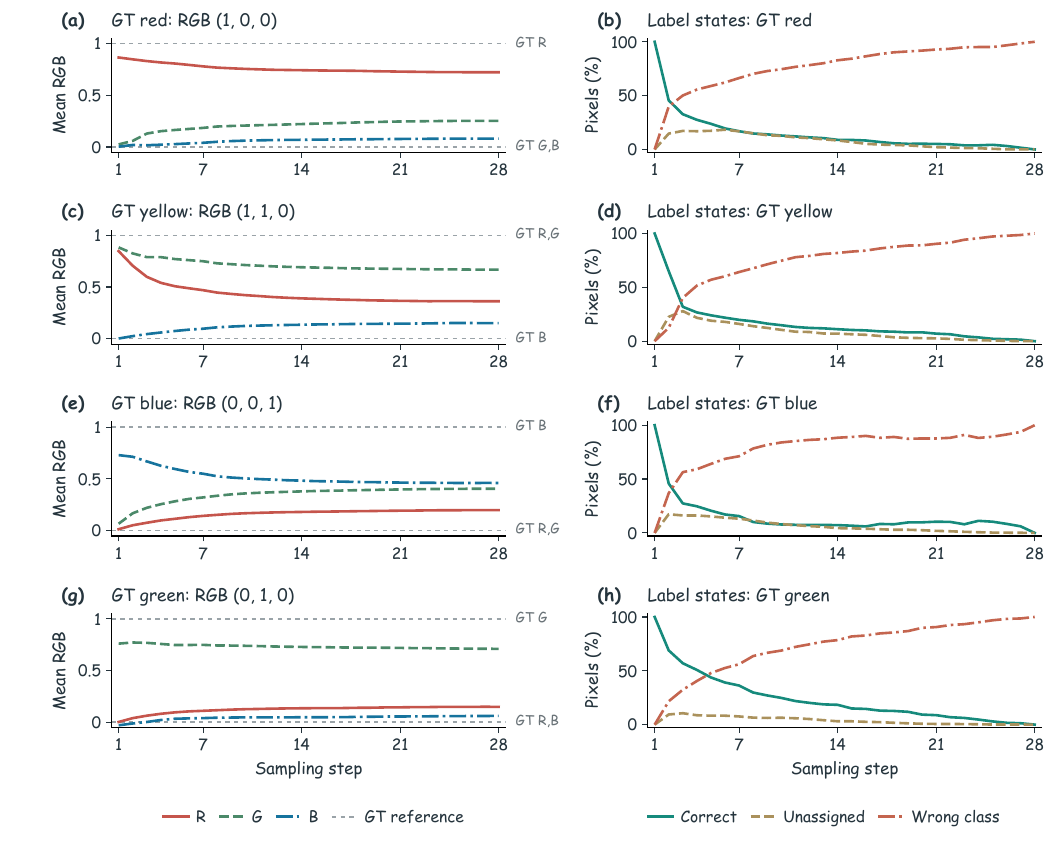}
\captionof{figure}{\textbf{Mean trajectories from correct to wrong-class predictions.} The display follows Fig.~\ref{fig:rgb-UW}, using 1,000 pixels per GT color that are initially correct and misclassified after full sampling.}
\label{fig:rgb-CW}
\end{minipage}\vspace{9pt}}]
\subsection{RGB Responses and Label Transitions}
We trace two error transitions during full sampling (Figs.~\ref{fig:rgb-UW} and~\ref{fig:rgb-CW}).

To examine these transitions on COCO-Stuff, we sample pixels that are initially unassigned and later misclassified, or initially correct and later misclassified.
For each transition, we randomly select 1,000 pixels per GT color (red, yellow, blue, or green) and track their mean RGB responses and merged label states.

Fig.~\ref{fig:rgb-UW} shows how increased coverage can accompany wrong class assignments.
Initial color responses are weak, leaving the pixels unassigned.
During subsequent updates, non-target color components strengthen as the unassigned fraction falls and misclassification rises.

\newpage
For GT-blue pixels, the mean blue component decreases from 0.28 to 0.07 while red and green increase, moving the response away from the GT color.
Thus, assigning classes to previously unassigned pixels does not necessarily recover their correct semantics.

Fig.~\ref{fig:rgb-CW} shows how initially correct predictions deteriorate.
Their first responses are close to the GT colors, but later updates weaken target-color components and introduce other components.
For GT-yellow pixels, red weakens relative to green, disrupting the initial yellow response.
The correct fraction falls as misclassification rises.
These trajectories reveal two sources of wrong-class predictions: assigning wrong classes to unassigned pixels and overwriting initially correct labels.
They help explain the broader coverage but lower mIoU of full sampling in Fig.~\ref{fig:inference-parameters}(b) of the main~paper, supporting preservation of initial semantic structure followed by palette-guided refinement.

\FloatBarrier

\clearpage
\onecolumn
\section{Additional Qualitative Results}
\label{app:qualitative}
This section presents additional segmentation visualizations.
Sec.~\ref{app:instruction-output-examples} pairs color instructions with the corresponding segmentation outputs.
Secs.~\ref{app:qualitative-semantic} and~\ref{app:qualitative-open-vocabulary} provide qualitative results for semantic and open-vocabulary segmentation, respectively.

\subsection{Instructions and Segmentation Outputs}
\label{app:instruction-output-examples}
\par\addvspace{8pt}

\noindent\begin{minipage}{\textwidth}
\centering
\captionsetup{skip=3pt}
\includegraphics[width=\linewidth]{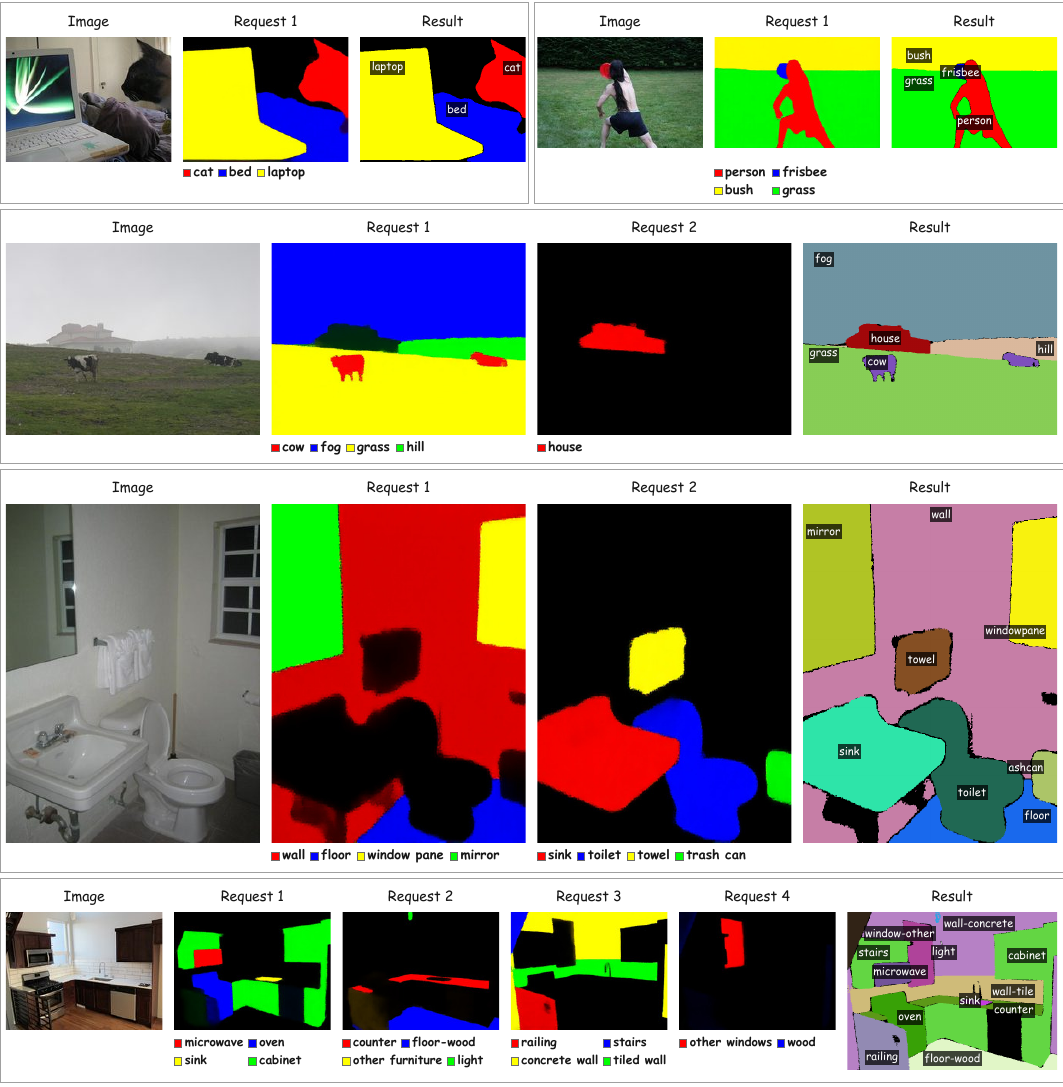}
\captionof{figure}{\textbf{Instructions and segmentation outputs.} Class--color assignments are shown below each request. Results show decoded masks combining the request predictions.}
\label{fig:appendix-instruction-output-examples}
\end{minipage}

\clearpage
{\nolinenumbers
\noindent\begin{minipage}{\textwidth}
\centering
\captionsetup{skip=3pt,hypcap=false}
\includegraphics[width=\linewidth]{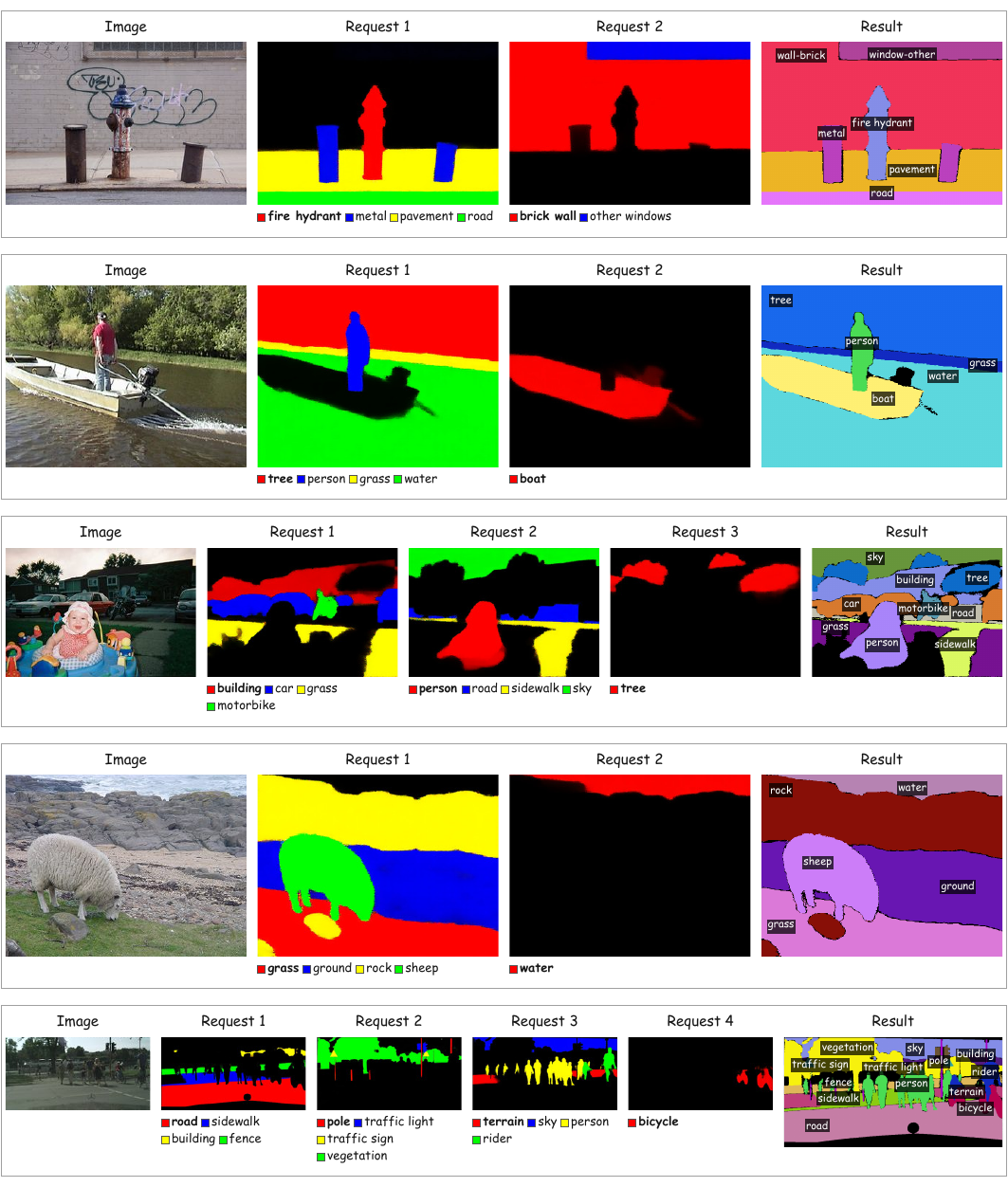}
\captionof{figure}{\textbf{Instructions and segmentation outputs.} See Fig.~\ref{fig:appendix-instruction-output-examples} for the visualization format.}
\label{fig:appendix-instruction-output-more}
\end{minipage}\par}

\clearpage
\newcommand{\pgsegappendixmosaic}[2]{%
  \includegraphics[width=\linewidth]{figures/appendix/mosaics_v3/#2.pdf}%
  \smash{\llap{\includegraphics[width=\linewidth,page=#1]{figures/appendix/mosaic_watermarks.pdf}}}}

\subsection{Semantic Segmentation}
\label{app:qualitative-semantic}
\noindent\begin{minipage}{\textwidth}
\centering
\captionsetup{skip=3pt}
\pgsegappendixmosaic{1}{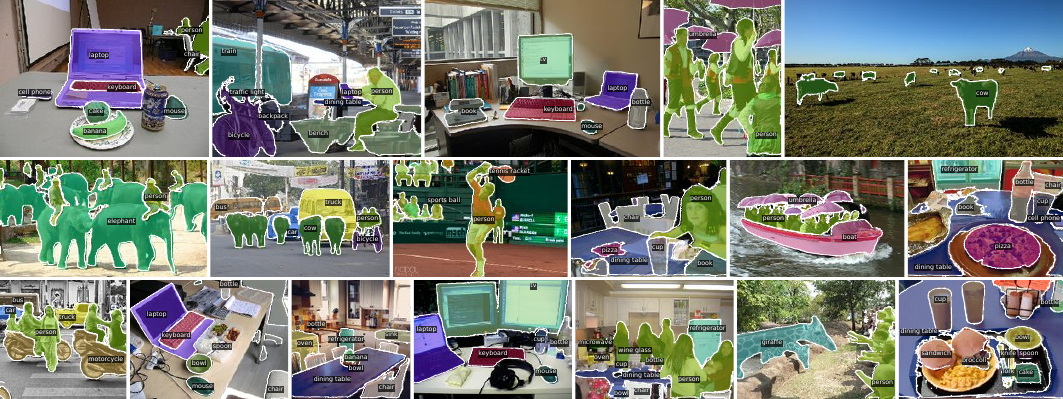}
\captionof{figure}{\textbf{PGSeg results on COCO-Object.}}
\label{fig:appendix-semantic}
\label{fig:appendix-coco-object}
\end{minipage}

\par\vspace{8pt}
\noindent\begin{minipage}{\textwidth}
\centering
\captionsetup{skip=3pt}
\pgsegappendixmosaic{2}{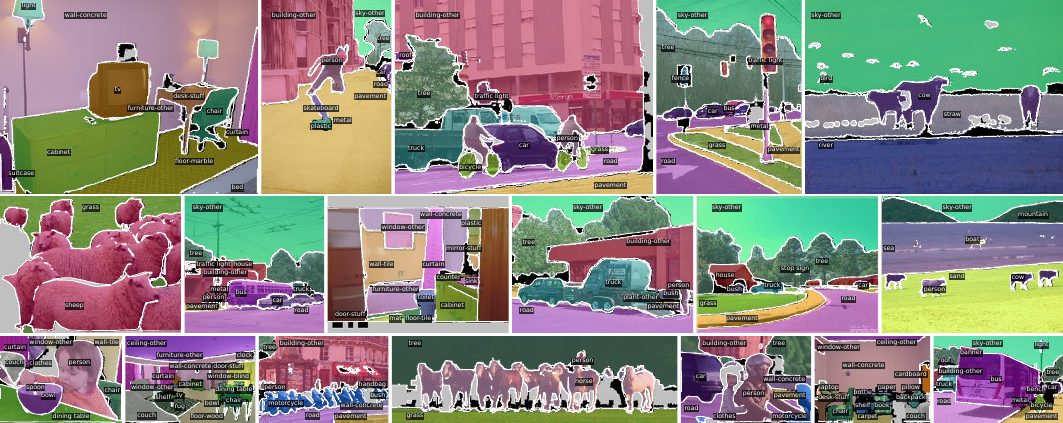}
\captionof{figure}{\textbf{PGSeg results on COCO-Stuff.}}
\label{fig:appendix-coco-stuff}
\end{minipage}

\par\vspace{8pt}
\noindent\begin{minipage}{\textwidth}
\centering
\captionsetup{skip=3pt}
\pgsegappendixmosaic{3}{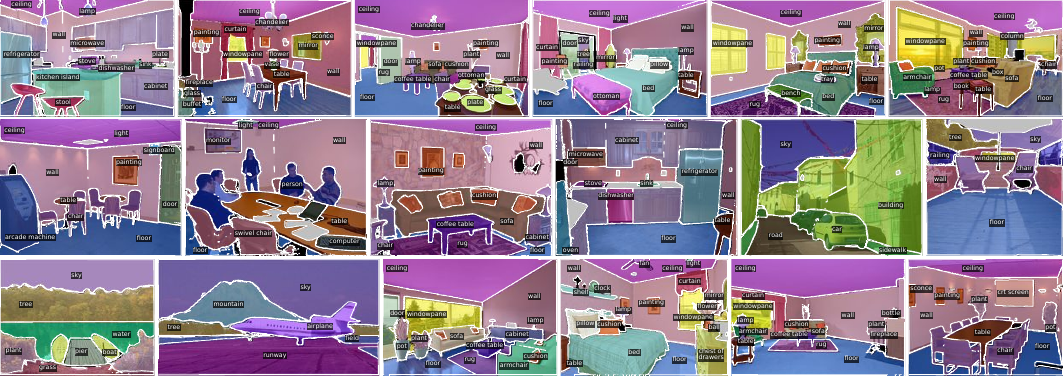}
\captionof{figure}{\textbf{PGSeg results on ADE20K.}}
\label{fig:appendix-ade20k-semantic}
\end{minipage}

\clearpage
\subsection{Open-Vocabulary Segmentation}
\label{app:qualitative-open-vocabulary}
\noindent\begin{minipage}{\textwidth}
\centering
\captionsetup{skip=3pt}
\pgsegappendixmosaic{4}{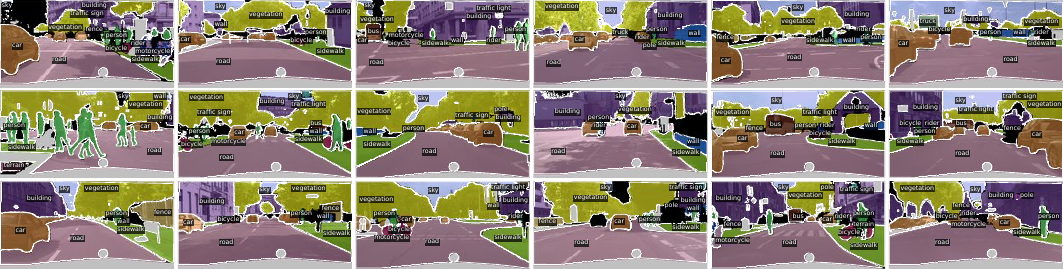}
\captionof{figure}{\textbf{PGSeg results on Cityscapes (City-19).}}
\label{fig:appendix-open-vocabulary}
\label{fig:appendix-city}
\end{minipage}

\par\vspace{8pt}
\noindent\begin{minipage}{\textwidth}
\centering
\captionsetup{skip=3pt}
\pgsegappendixmosaic{5}{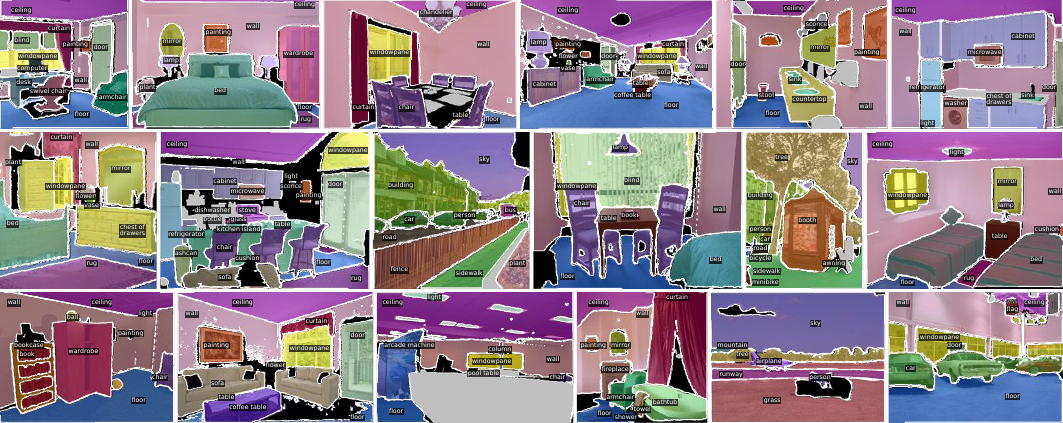}
\captionof{figure}{\textbf{PGSeg results on A-150.}}
\label{fig:appendix-ade150}
\end{minipage}

\par\vspace{8pt}
\noindent\begin{minipage}{\textwidth}
\centering
\captionsetup{skip=3pt}
\pgsegappendixmosaic{6}{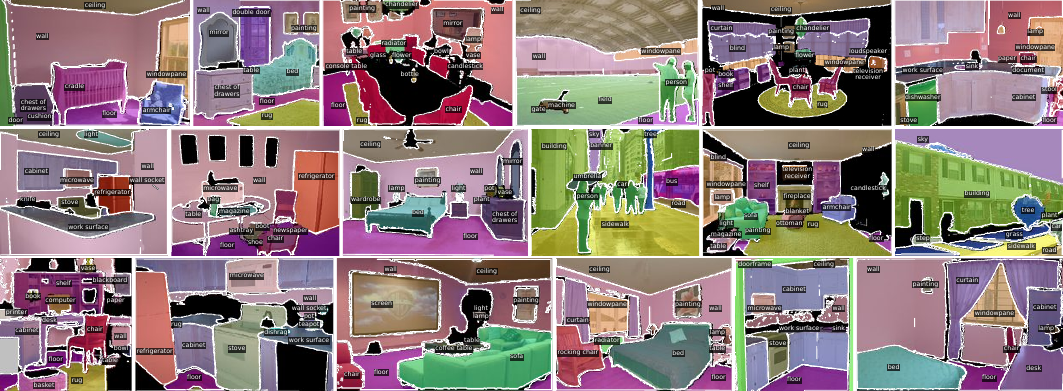}
\captionof{figure}{\textbf{PGSeg results on A-847.}}
\label{fig:appendix-ade847}
\end{minipage}

\clearpage
\noindent\begin{minipage}{\textwidth}
\centering
\captionsetup{skip=3pt}
\pgsegappendixmosaic{7}{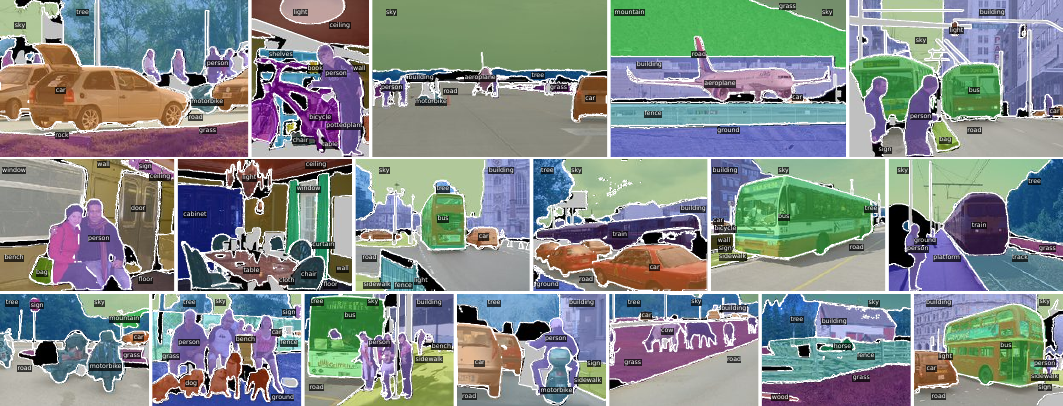}
\captionof{figure}{\textbf{PGSeg results on PASCAL Context (PC-59).}}
\label{fig:appendix-pc59}
\end{minipage}

\par\vspace{8pt}
\noindent\begin{minipage}{\textwidth}
\centering
\captionsetup{skip=3pt}
\pgsegappendixmosaic{8}{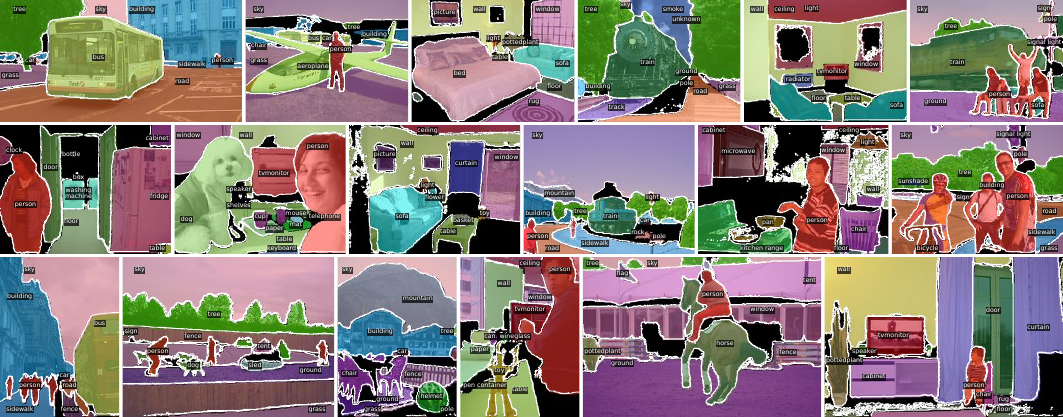}
\captionof{figure}{\textbf{PGSeg results on PASCAL Context (PC-459).}}
\label{fig:appendix-pc459}
\end{minipage}

\end{document}